\ifdefined\pdfminorversion\pdfminorversion=7\relax\fi

\PassOptionsToPackage{table}{xcolor}
\documentclass{article}
\usepackage{iclr2027_conference,times}
\usepackage[T1]{fontenc}

\usepackage{amsmath,amsfonts,bm}

\def\eqref#1{equation~\ref{#1}}

\def\1{\bm{1}}

\DeclareMathAlphabet{\mathsfit}{\encodingdefault}{\sfdefault}{m}{sl}
\SetMathAlphabet{\mathsfit}{bold}{\encodingdefault}{\sfdefault}{bx}{n}

\usepackage{url}
\usepackage{xurl}
\usepackage{booktabs}
\usepackage{amssymb}
\usepackage{multirow}
\usepackage{longtable}
\usepackage{graphicx}
\usepackage{xcolor}
\usepackage{tabularx}
\usepackage{adjustbox}
\usepackage{makecell}
\usepackage{pifont}
\usepackage{placeins}
\usepackage{float}
\usepackage{wrapfig}
\usepackage{tcolorbox}
\tcbuselibrary{breakable}
\usepackage{tikz}
\usetikzlibrary{arrows.meta,positioning,calc,fit}

\usepackage{hyperref}
\usepackage{rsi-preprint}

\title{RSIBench: Can AI Agents \mbox{Improve Their Own Harnesses?}}

\author{\noindent\hbox to \linewidth{\strut \RSIName{Yuxuan~Zhang}{1,2,*,\S}\RSINameGap \RSIName{Haoxiang~Cao}{6,*}\RSINameGap \RSIName{Weicheng~Gu}{6,*}\RSINameGap \RSIName{Weichu~Xie}{6,*}\RSINameGap \RSIName{Hao~Zhang}{6,*}\RSINameGap \RSIName{Yiwen~Xie}{6,*}}\endgraf
  \noindent\hbox to \linewidth{\strut \RSIName{Zhishang~Xiang}{6,*}\RSINameGap \RSIName{Junwen~Miao}{7,*}\RSINameGap \RSIName{Dingjie~Song}{8,*}\RSINameGap \RSIName{Zining~Huang}{6,*}\RSINameGap \RSIName{Liya~Zhu}{6,*}\RSINameGap \RSIName{Jiarong~Liang}{6}}\endgraf
  \noindent\hbox to \linewidth{\strut \RSIName{Cong~Wei}{6}\RSINameGap \RSIName{Rui-Jie~Zhu}{12}\RSINameGap \RSIName{Ruoxi~Ning}{6}\RSINameGap \RSIName{Haohang~Huang}{6}\RSINameGap \RSIName{Xuan~Lu}{6}\RSINameGap \RSIName{Wenlong~Deng}{1}}\endgraf
  \noindent\hbox to \linewidth{\strut \RSIName{Jingzhe~Ding}{14}\RSINameGap \RSIName{Yifu~Luo}{6}\RSINameGap \RSIName{Zehao~Jin}{9}\RSINameGap \RSIName{Zelin~Zhao}{9}\RSINameGap \RSIName{Hao~Yu}{6}\RSINameGap \RSIName{Shukai~Liu}{6}\RSINameGap \RSIName{Siwei~Wu}{6}}\endgraf
  \noindent\hbox to \linewidth{\strut \RSIName{Zhiheng~Lyu}{6}\RSINameGap \RSIName{Jiajun~Shi}{6}\RSINameGap \RSIName{Yu~Wang}{6}\RSINameGap \RSIName{Yueyang~Wang}{6}\RSINameGap \RSIName{Yuxuan~Wu}{10}\RSINameGap \RSIName{Jingyuan~Zhang}{9}}\endgraf
  \noindent\hbox to \linewidth{\strut \RSIName{Han~Zhou}{6}\RSINameGap \RSIName{Penghui~Du}{6}\RSINameGap \RSIName{Xingwei~Qu}{11}\RSINameGap \RSIName{Haodong~Duan}{6}\RSINameGap \RSIName{Ziyang~Wu}{4}\RSINameGap \RSIName{Cheng~Luo}{5}}\endgraf
  \noindent\hbox to \linewidth{\strut \RSIName{Jun~Feng}{6}\RSINameGap \RSIName{Yuyu~Zhang}{6}\RSINameGap \RSIName{Mohan~Zhang}{6}\RSINameGap \RSIName{Xiaoyu~Shen}{6}\RSINameGap \RSIName{Yaxin~Du}{6}\RSINameGap \RSIName{Chengyi~Yang}{6}}\endgraf
  \noindent\hbox to \linewidth{\strut \RSIName{Zhiling~Yan}{8}\RSINameGap \RSIName{Yuwen~Li}{6}\RSINameGap \RSIName{Haotian~Luo}{6}\RSINameGap \RSIName{Xian~Wu}{6}\RSINameGap \RSIName{Jiajun~Wu}{6}\RSINameGap \RSIName{Shaoyong~Li}{6}\RSINameGap \RSIName{Yipeng~Zhu}{1}}\endgraf
  \noindent\hbox to \linewidth{\strut \RSIName{Zhengkang~Guo}{6}\RSINameGap \RSIName{Tuney~Zheng}{6}\RSINameGap \RSIName{Jian~Yang}{6}\RSINameGap \RSIName{Yuhao~Wu}{6}\RSINameGap \RSIName{Chenghua~Lin}{11}\RSINameGap \RSIName{Ge~Zhang}{6,\textdagger}}\endgraf
  \noindent\hbox to \linewidth{\strut \RSIName{Dongfu~Jiang}{6,\textdagger}\RSINameGap \RSIName{Ping~Nie}{6,\textdagger}\RSINameGap \RSIName{Rui~Meng}{13,\textdagger}\RSINameGap \RSIName{Wenhu~Chen}{6,\textdagger}\RSINameGap \RSIName{Shen~Yan}{6,\textdagger}\RSINameGap \RSIName{Kelsey~R.~Allen}{1,2,3,\textdagger}}\endgraf}
\newcommand{\RSIaffiliations}{\noindent\hbox to \linewidth{\strut \RSIAff{1}{University of British Columbia}\hspace{8.5pt}\RSIAff{2}{Vector Institute}\hspace{8.5pt}\RSIAff{3}{Canada CIFAR AI Chair}\hfil}\par
  \noindent\hbox to \linewidth{\strut \RSIAff{4}{University of California, Berkeley}\hspace{8.5pt}\RSIAff{5}{Caltech}\hspace{8.5pt}\RSIAff{6}{University of Waterloo}\hfil}\par
  \noindent\hbox to \linewidth{\strut \RSIAff{7}{Carnegie Mellon University}\hspace{8.5pt}\RSIAff{8}{Lehigh University}\hspace{8.5pt}\RSIAff{9}{Georgia Institute of Technology}\hfil}\par
  \noindent\hbox to \linewidth{\strut \RSIAff{10}{University of Oxford}\hspace{8.5pt}\RSIAff{11}{University of Manchester}\hfil}\par
  \noindent\hbox to \linewidth{\strut \RSIAff{12}{University of California, Santa Cruz}\hspace{8.5pt}\RSIAff{13}{Google}\hspace{8.5pt}\RSIAff{14}{Columbia University}\hfil}\par}

\newcommand{\RSIcredits}{\RSIsup{*}\kern1.7pt Core Contributors.\qquad
  \RSIsup{\S}\kern1.7pt Project Lead.\qquad
  \RSIsup{\textdagger}\kern1.7pt Senior Authors.}

\newcommand{\benchmark}{\textsc{RSIBench}}
\iclrfinalcopy
\begin{document}

\maketitle

\begin{abstract}
\exhyphenpenalty=10000\relax
Recursive self-improvement (RSI) rests on a simple loop: an AI system improves
itself, and each updated version repeats the process. As agent
harnesses increasingly shape how language models use context, tools, and
feedback, evolving those harnesses offers a plausible near-term way to realize this loop. \textbf{But can today's agents improve their own harnesses? Do these gains generalize to unseen tasks? Which harness changes help?} To answer these questions, we introduce \benchmark{}, a benchmark that tests whether agents can improve their own harnesses. At each round, an
agent uses task trajectories to revise its open-source Pi harness, while the model weights remain fixed. If a harness revision improves performance on training tasks, it replaces the current harness. The agent then uses the revised harness to solve tasks and propose the next revision. Unlike most prior work, we evaluate the final harness on \emph{held-out tasks}. We evaluate seven models on 100 tasks across Terminal, Environment Learning, Software Engineering, and Science. We define \emph{RSI lift} as the final harness's held-out score minus the initial harness's held-out score. Claude Opus 5 achieves an RSI lift of $+8.33$ percentage points (pp) across all held-out tasks. However, for GPT-5.5, the overall gain is small ($+0.55$~pp) and uneven: it improves on Science training tasks but loses $8.33$~pp on held-out tasks, and cross-domain transfer varies across source--target pairs, underscoring the importance of evaluating RSI on held-out tasks.
Overall, \benchmark{} provides an empirical testbed for a concrete step toward RSI: whether a model can revise its own harness under an inherited loop and generalize those gains to unseen tasks.

\end{abstract}

\begin{figure}[t]
  \centering
  \includegraphics[width=1.0\linewidth]{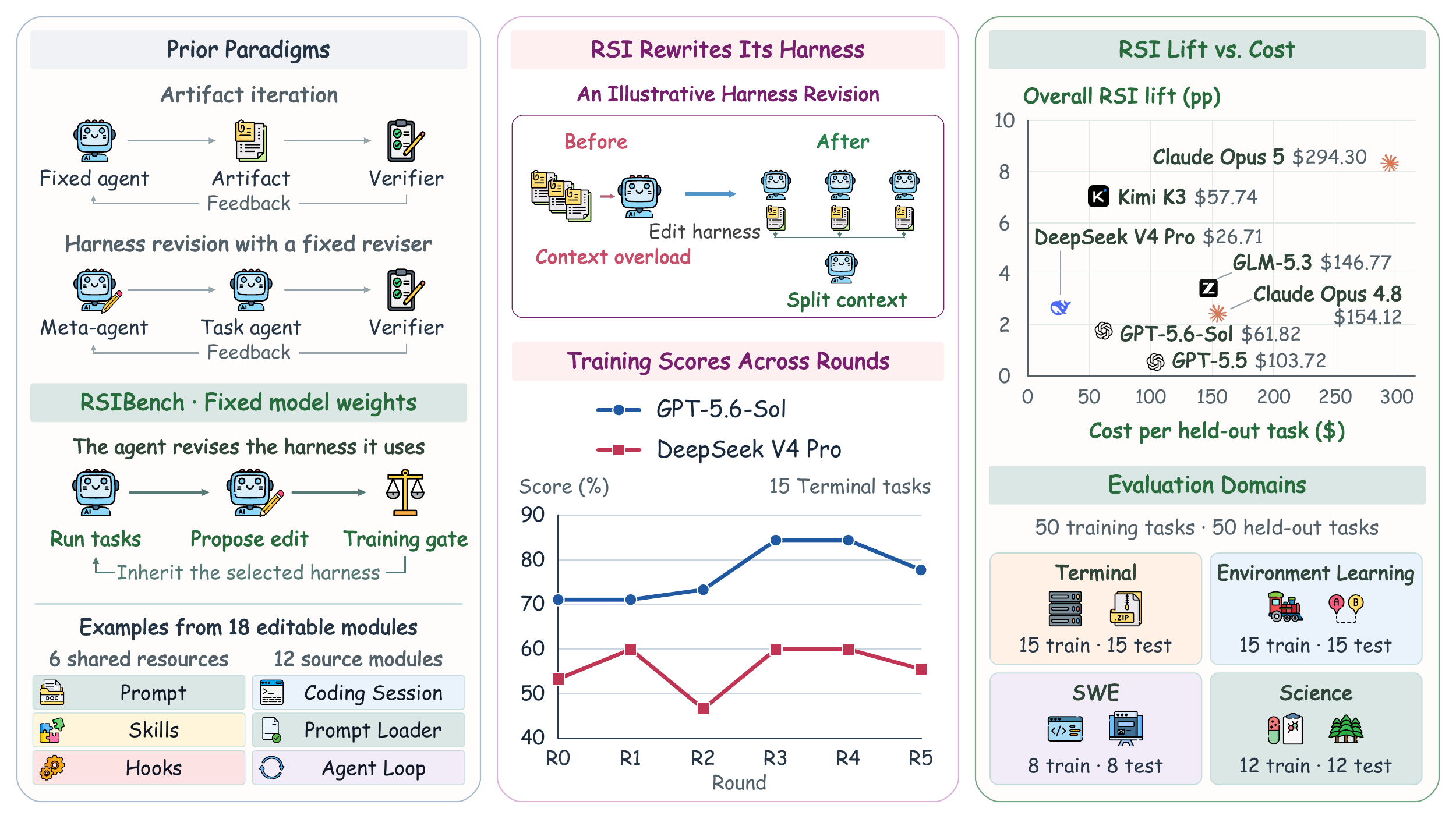}
  \fontsize{9}{10.35}\selectfont
  \setlength{\abovecaptionskip}{5pt}
  \caption{\textbf{Left:} comparison of three paradigms. In
  \benchmark{}, the revised harness helps produce its next revision. \textbf{Middle:}
  a conceptual illustration of splitting an overloaded context among subagents
  (top; Section~\ref{sec:main-results-trajectories} analyzes concrete empirical
  revisions from the main runs). The curves show training scores on 15 Terminal
  tasks for the two main runs with a full candidate evaluation in every
  round (bottom). R0 shows the initial score. R1--R5 show each candidate's
  score, including rejected candidates. \textbf{Right:} held-out RSI lift versus cost per test
  task for seven models (top); four evaluation domains with separate training
  and held-out tasks (bottom).}
  \label{fig:rsibench-overview}
\end{figure}

\section{Introduction}

\begingroup
\setlength{\parskip}{0pt}
\centering
{\normalsize\fontencoding{T1}\fontfamily{ptm}\selectfont\itshape
``Once we have devised programs with a genuine capacity for self-improvement\\
a rapid evolutionary process will begin.''\par}
\noindent\makebox[\linewidth][r]{\normalsize\textemdash\ Marvin Minsky}\par
\endgroup

Recursive self-improvement (RSI) is the process in which an AI system repeatedly improves itself. It has long been proposed as a possible path toward artificial general intelligence (AGI)~\citep{good1966speculations}. For this loop to continue, each improved system must be able to produce a further useful improvement. How much of this self-improvement loop can today's AI agents realize? One way to test this question is to let a language-model agent revise its own \emph{harness}. A harness is the software stack governing how a model inspects state, invokes tools, and verifies outputs, comprising prompts, skills, the control loop, context management, and the tool runtime~\citep{weng2026harness}. With model weights fixed, modifying this stack alone can markedly affect both accuracy and cost.

Harness design matters especially in long-horizon tasks, where tool outputs,
intermediate results, and records of failed attempts accumulate.
Keeping every observation in the model's context is impractical; a harness can
save task records in files and pass selected records to the model on later
calls~\citep{weng2026harness}. It also specifies how the agent calls tools,
verifies results, and delegates work to subagents.
Figure~\ref{fig:rsibench-overview} conceptually illustrates how dividing a long task
among subagents can reduce the context each one needs to manage.
Because the harness itself
is an editable codebase, an agent can inspect and change the code behind these
choices. These edits, in turn, can change what the agent sees, how it acts,
and how it verifies results on later tasks.

For harness evolution to form a recursive loop, the agent must use the revised
harness in the next round, solve tasks with it, and use the resulting
trajectories to propose the next revision. We call this \emph{recursive harness
self-improvement}: each revised harness participates in producing the next one.

Existing work evaluates parts of this loop. Some benchmarks test agents that
improve programs, datasets, or training
procedures~\citep{rsiexam2026,meng2026rsibenchdata,chi2026ai4aibench}.
Recent studies also test agents that revise
harnesses~\citep{huang2026evobenchlanguagemodelsimprove,zhang2026selfharness}.
However, three questions remain: Can today's agents keep improving their own
harnesses when each revised harness is used to propose the next revision? Do
the gains generalize to unseen tasks and other domains? Which harness changes
help, and does the answer depend on the model?

\begin{figure}[!htb]
  \centering
  \includegraphics[width=\textwidth]{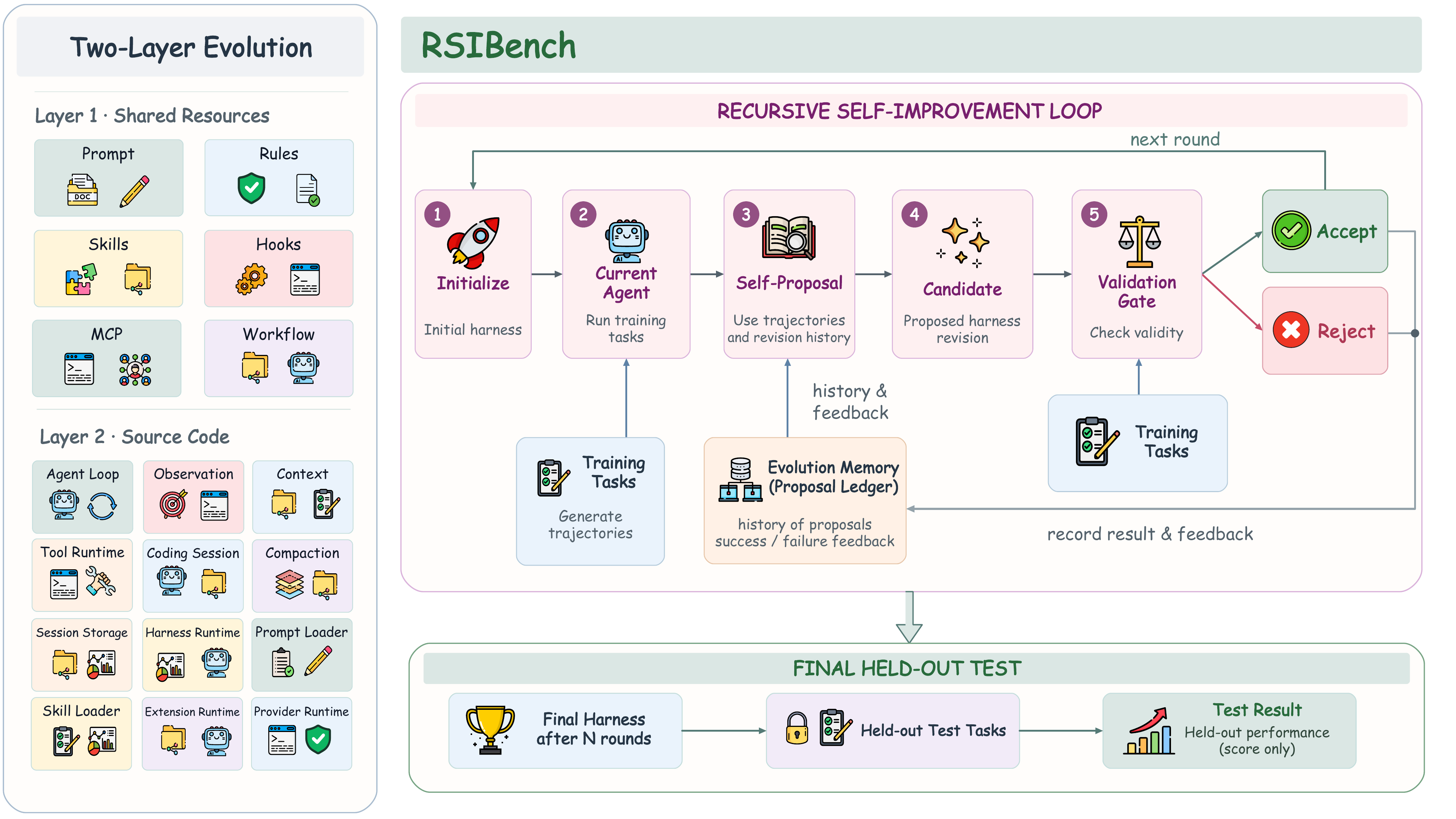}
  \caption{Harness revision and evaluation in \benchmark{}. Left: editable
  shared resources and Pi source-code modules. Top right: the agent runs
  training tasks with the current harness and uses the resulting trajectories
  to propose a revision. A fixed rule checks the revision and its training-task
  performance. If accepted, the revised harness is used in the next round;
  otherwise the current harness remains. Bottom right: after the final round,
  we evaluate the final harness on held-out tasks.}
  \label{fig:rsibench-pipeline}
\end{figure}

To answer these questions, we introduce \benchmark{}. Each model starts from the
same open-source Pi harness~\citep{zechner2026pi} and may revise 18 editable
parts of that harness (Figure~\ref{fig:rsibench-pipeline}, left), from prompts
and context management to the agent loop and tool runtime, while its model weights remain
fixed. At each round, the agent
reviews its training-task records: agent messages, tool calls and outputs,
produced code and other artifacts, and the corresponding task scores. It then
proposes a harness revision. We keep the revision for the next round only
if it raises the mean training score, improves at least two tasks, and avoids
severe regressions on tasks the current harness solved. After five rounds, we score the initial
and final harnesses on the same unseen tasks and define \emph{RSI lift} as the
final score minus the initial score. The 100 tasks span Terminal, Environment
Learning, Software Engineering (SWE), and Science; we test seven models on
these tasks.

Across our 28 single-search five-round runs, all seven models obtain positive
overall held-out RSI lift (Table~\ref{tab:main-results}). Claude Opus 5 improves in all four domains,
with an overall RSI lift of $8.33$ percentage points (pp).
In SWE, it adds a completion check that prompts the agent to review the request
and rerun targeted tests; its held-out score rises from 66.67 to 79.17.

\paragraph{Can an agent build on its own revisions?}
In eight of the 28 runs, an agent builds on an earlier revision with at least one further accepted edit, and seven of those eight runs improve on held-out tasks. In the final round, four of the five accepted revisions come from agents already using a revised harness (Appendix~\ref{app:training-outcomes}, Table~\ref{tab:revision-chains}). Earlier edits can also intervene while the agent proposes later revisions. For example, on Environment Learning, Kimi K3 receives a reminder it added in round 1 as it writes its round-5 revision. It then reads the result of the candidate's self-check, and the revision is accepted (Section~\ref{sec:main-results-trajectories}).

\paragraph{Do harness gains generalize within and across domains?}
Within the same domain, held-out scores improve in 16 of the 21 runs
with an accepted revision.
We also test three models on all 12 directed domain pairs
(Figure~\ref{fig:cross-domain-heatmap}). Their mean cross-domain gains
range from $-0.89$ to $+5.00$~pp.

\paragraph{Which harness changes actually help?}
The answer depends on the model. When we restrict edits to Prompt on
Terminal, Opus 5 gains $15.56$~pp and DeepSeek V4 Pro loses $4.44$~pp
relative to their respective starting scores
(Table~\ref{tab:selected-single-surface-results}).

Our contributions are summarized as follows:

\textbf{(1) Benchmark for Recursive Harness Self-Improvement:} We introduce
\benchmark{}, a benchmark of 100 verifier-backed tasks across four domains with
disjoint training and held-out splits, in which a fixed-weight model can revise 18
modules of its Pi harness and inherits accepted revisions to both solve tasks
and propose subsequent edits.

\textbf{(2) Empirical Analysis of Harness RSI:} Across 28 single-search five-round runs covering seven models, the end-to-end recursive protocol achieves task-weighted held-out RSI lifts ranging from $+0.55$ to $+8.33$~pp. Initial task scores show little rank correlation with RSI lift across these 28 runs (Spearman $\rho = -0.018$, $p = 0.929$).

\textbf{(3) Held-Out Generalization and Cross-Domain Transfer:} We show that
training-selected revisions do not always generalize to held-out tasks
and that cross-domain transfer is selective and asymmetric. For example,
Claude Opus 5's SWE-evolved harness improves performance on Science
($+16.67$~pp) while reducing it on Environment Learning ($-4.38$~pp); across
three evaluated models, mean off-diagonal transfer ranges from $-0.89$ to
$+5.00$~pp and remains sensitive to shared target-domain baselines.

\textbf{(4) Model-Specific Harness Sensitivity:} Through module-level edit
analyses and single-surface experiments, we show that both editing behavior
and effective harness surfaces are model-dependent. Evolving the same module
can help one model and hurt another, and the modules a model edits most
frequently are not always those that perform best on held-out tasks.

\FloatBarrier
\section{Related Work}
\label{sec:related-work}

\subsection{Recursive Self-Improvement}

Good proposed that a machine capable of designing more capable machines could
set off a cycle of improvement~\citep{good1966speculations}. The G\"odel Machine
formalizes self-modification: it rewrites its own code when it can prove that
the change improves its expected utility under specified assumptions
\citep{schmidhuber2006goedelmachinesselfreferentialuniversal}. The Darwin
G\"odel Machine instead evaluates changes to a coding agent's own code on
tasks and uses revised agents to generate further changes
\citep{zhang2026darwingodelmachineopenended}. Self-Harness also
lets the current harness propose its next revision. It uses held-out scores
to check for regressions before accepting an edit~\citep{zhang2026selfharness}.
In \benchmark{}, only training tasks guide selection. This lets us ask how
often a revision that passes selection improves performance on tasks that
played no part in that decision.

\subsection{Harness Engineering}

A harness organizes how a model receives context, calls tools, delegates work,
and checks results~\citep{weng2026harness}. Prior benchmarks study persistent
memory, skills, and workspaces
\citep{wei2025evomemory,wang2026evomembench,he2026memoryarena,xu2026evoarena,zheng2025lifelongagentbench,xue2026pastbench,gao2026evoagentbench};
EvoTest, SEA-Eval, and SEAGym also evaluate adaptation across task sequences
\citep{he2025evotest,jiang2026seaeval,zheng2026seagym}. Evo-Bench edits agent
code and prompts, but uses a separate, fixed harness to propose those edits
\citep{huang2026evobenchlanguagemodelsimprove}. In \benchmark{}, the same
inherited harness governs task execution and the next proposal.
Table~\ref{tab:rsi-comparison} in Appendix~\ref{app:extended-related-work}
compares the benchmarks by what they edit and how they measure improvement.

\subsection{Cross-Domain Transfer}

CodeI/O trains on code-derived input--output examples and reports gains on
scientific, logical, and symbolic reasoning tasks~\citep{li2025codei}. In
single-domain reinforcement-learning experiments, GURU finds that Math, Code,
and Science test tasks benefit from training on other domains, while Logic,
Simulation, and Tabular tasks generally require training in their own domains
\citep{cheng2026revisiting}. These studies update model weights. We test which
domains benefit when an agent evolves its harness on a different domain while
keeping model weights fixed.
\section{\benchmark{}}
\label{sec:method}

\subsection{Formalizing Recursive Harness Self-Improvement}
\label{sec:rsi-formalization}

In recursive harness self-improvement, the harness inherited at round $t$ executes the training tasks and inspects the resulting trajectories to propose the candidate for round $t+1$. We represent the system state at round $t$ as
\begin{equation}
  A_t = (M, H_t, L_t, B_t), \qquad H_t = (R_t, C_t),
  \label{eq:agent-state}
\end{equation}
where $M$ is a frozen foundation model, $H_t$ is the active harness consisting of resources (such as prompts and skills) $R_t$ and source code $C_t$, $L_t$ logs prior proposals and their acceptance outcomes, and $B_t$ is the remaining budget. Both $M$ and the external evaluation environment stay fixed across rounds. Each round updates the state through three stages:
\begin{equation}
  A_t
  \xrightarrow{\mathrm{execute}}
  \mathcal{T}_t
  \xrightarrow{\mathrm{revise}}
  \widetilde{A}_{t+1}
  \xrightarrow{\mathrm{select}}
  A_{t+1}.
  \label{eq:rsibench-generation}
\end{equation}

Starting from $A_t$, the agent runs $H_t$ on the training tasks to collect trajectories $\mathcal{T}_t$, then conditions on $(H_t, \mathcal{T}_t, L_t)$ to propose a candidate $\widetilde{A}_{t+1}$ with a revised harness $\widetilde{H}_{t+1}$.
Selection proceeds in two steps. First, we verify that all edits remain within the permitted file surface and that the modified agent launches cleanly (Appendix~\ref{app:harness-editable-surface}). Second, valid candidates are evaluated against $H_t$'s cached training scores and accepted only if they raise the mean score, improve at least two tasks, and cause no severe regression on previously solved tasks (Appendix~\ref{app:training-selection} specifies the exact thresholds and early-screening procedure).
If we accept the proposal, we set $H_{t+1} = \widetilde{H}_{t+1}$.
Otherwise, $H_{t+1} = H_t$. In both cases, we update $L_t$ and $B_t$
to form $A_{t+1}$ (Appendix~\ref{app:full-rsi-formalization}).

\subsection{Benchmark Tasks}
\label{sec:benchmark-construction}

\benchmark{} comprises 100 verifier-backed tasks drawn from Terminal-Bench 2.1~\citep{merrill2026terminalbench}, EdgeBench~\citep{zhu2026edgebench}, DeepSWE~\citep{huang2026deepswe}, and ScienceAgentBench~\citep{chen2025scienceagentbench}. Spanning four domains (Terminal, Environment Learning, SWE, and Science), the tasks are partitioned evenly within each domain into a total of 50 training and 50 held-out test tasks (Table~\ref{tab:benchmark-tasks}; full inventory in Appendix~\ref{app:task-inventory}). Training tasks provide the trajectories for proposing revisions and the scores for selecting them, whereas held-out instances, trajectories, and scores remain strictly withheld during revision and are evaluated only after the process concludes. Within this revision loop, the agent may modify 18 designated components of the Pi harness, while model weights, task definitions and splits, verifiers, sandboxes, permissions, tool versions, and budget limits are held fixed.

\begin{table}[!htb]
\centering
\caption{\benchmark{} tasks by domain, split equally between training and held-out testing.}
\label{tab:benchmark-tasks}
\vspace{5pt}
\footnotesize
\setlength{\tabcolsep}{5pt}
\renewcommand{\arraystretch}{1.12}
\newcommand{\taskdomain}[2]{\makecell[tl]{\textcolor{RSIInk}{\textbf{#1}}\\\textcolor{black!75}{#2}}}
\begin{tabularx}{\linewidth}{@{}l l >{\raggedright\arraybackslash}X c c@{}}
\toprule
\rowcolor{RSIhead}\textbf{Domain and Source} & \textbf{Environment} & \textbf{Task Selection}
  & \textbf{Train} & \textbf{Test} \\
\midrule
\taskdomain{Terminal}{Terminal-Bench 2.1} & Harbor &
  Excluded 7 multimodal tasks, 1 over-budget task, and 34 tasks
  that GLM-5.2 with Pi always solved.
  & 15 & 15 \\
\addlinespace[4pt]
\taskdomain{Environment Learning}{EdgeBench} & SForge &
  Among tasks with GLM-5.2 scores strictly between 0 and 1,
  kept the top 15 in each original split.
  & 15 & 15 \\
\addlinespace[4pt]
\taskdomain{SWE}{DeepSWE} & Harbor &
  Screened 50 tasks. Kept 30 on which neither GPT-5.6-Sol nor
  DeepSeek V4 Pro scored perfectly. Used 8 per split.
  & 8 & 8 \\
\addlinespace[4pt]
\taskdomain{Science}{ScienceAgentBench} & Harbor &
  Of 33 tasks, excluded 8 that GLM-5.2 with Claude Code always
  solved and 1 more to balance the splits.
  & 12 & 12 \\
\midrule
\rowcolor{RSIstripe}\multicolumn{2}{@{}l}{\textbf{Total}\quad 100 tasks from 4 suites} &
  Equal split within each domain
  & \textbf{50} & \textbf{50} \\
\bottomrule
\end{tabularx}
\par\vspace{3pt}
\fontsize{8}{9.5}\selectfont
\renewcommand{\arraystretch}{1.25}
\begin{tabularx}{\linewidth}{@{}>{\itshape}l >{\raggedright\arraybackslash}X@{}}
Selection & Appendix~\ref{app:benchmark-curation} details the screening
  and split rules for each domain. Training and test repositories are
  disjoint in SWE. \\
Evaluation & All domains use native verifiers with a $3{,}600$~s task timeout
  cap. Table~\ref{tab:complete-task-inventory}
  (Appendix~\ref{app:task-inventory}) lists all task IDs.
\end{tabularx}
\end{table}

\subsection{Evaluation Protocol and Metrics}
\label{sec:evaluation-methodology}

After five rounds ($T=5$), we evaluate the initial harness $H_0$ and final harness $H_T$ on the same held-out tasks. Both evaluations use the same task instances, verifiers, repeat schedules, and resource budgets. After the final round, we can also evaluate accepted intermediate states to examine how scores changed across rounds. We also run 30 rounds to test whether the agent continues to produce accepted revisions. Only the initial and final harnesses are evaluated on held-out tasks in this extension.

Let $D$ be a set of tasks, $q\in D$ a task, and $k$ the number of repeated
runs per task. For harness $H_t$ under the frozen model $M$, let
$s_{q,t,j}\in[0,1]$ be the verifier score on repeat $j$. We average scores
across repeats and report the task-set score on a percentage scale $[0,100]$:
\begin{equation}
  \operatorname{avg@k}(q,H_t)
  =
  \frac{1}{k}\sum_{j=1}^{k}s_{q,t,j},
  \qquad
  S_D(H_t)
  =
  \frac{100}{|D|}
  \sum_{q\in D}\operatorname{avg@k}(q,H_t).
  \label{eq:aggregate-score}
\end{equation}
Each model--domain pair contributes one five-round search to
Table~\ref{tab:main-results} (Appendix~\ref{app:experimental-details}).

Let $D_{\mathrm{test}}$ be the held-out tasks. Our primary metric, RSI lift, is
the difference between the final and initial scores on these tasks in
percentage points (pp):
\begin{equation}
  \Delta_{\mathrm{RSI}}
  =
  S_{D_{\mathrm{test}}}(H_T)
  -
  S_{D_{\mathrm{test}}}(H_0).
  \label{eq:rsi-lift}
\end{equation}
An RSI run is \emph{successful} when $\Delta_{\mathrm{RSI}}>0$.

Alongside RSI lift, we report overall and per-domain final scores, acceptance
rates, accepted revisions, and training-to-held-out generalization.
For GPT-5.6-Sol, we compare evolved Pi with frozen Codex on the same
tasks. Appendix~\ref{app:experimental-details} lists the harness versions
and configurations. Appendix~\ref{app:artifact-analysis} reports separate
five-round experiments with Codex and Claude Code~\citep{anthropic2026claudecode}.

\FloatBarrier
\section{Experiments}
\label{sec:experiments}

\definecolor{RSIRowBlue}{HTML}{EFF4FA}
\definecolor{RSIProductionBand}{HTML}{FFF9FA}
\definecolor{RSIMinimalBand}{HTML}{F5F4FC}
\begin{samepage}
We evaluate seven frozen foundation models on \benchmark{}: Claude Opus 5 and
Claude Opus 4.8~\citep{anthropic2026opus5,anthropic2026opus48}, GPT-5.6-Sol and
GPT-5.5~\citep{openai2026gpt56release,openai2026gpt55},
GLM-5.3~\citep{zai2026glm53}, Kimi K3~\citep{kimi2026k3}, and DeepSeek V4
Pro~\citep{deepseek2026v4pro}. Following the five-round protocol in
Section~\ref{sec:method}, we first report main held-out RSI lifts and
training-to-test generalization (Section~\ref{sec:main-results}), then examine
how accepted edits alter execution trajectories
(Section~\ref{sec:main-results-trajectories}). We next test cross-domain
transfer (Section~\ref{sec:generalization}), analyze module-level edits and
single-surface ablations (Section~\ref{sec:module-editing}), probe 30-round
horizons (Section~\ref{sec:horizon}), and compare harness-evolution costs
against post-training estimates (Section~\ref{sec:posttraining-comparison}).
\par
\end{samepage}

\subsection{Can Agents Improve Their Own Harnesses?}
\label{sec:main-results}

\begin{table*}[t]
\centering
\small
\definecolor{secondcolor}{HTML}{E0EDFC}
\definecolor{gain}{HTML}{006D67}
\definecolor{loss}{HTML}{B6333B}
\newcommand{\pairedscore}[3]{\makebox[2.3em][r]{#1}\kern.18em\makebox[3.5em][r]{{\fontsize{8}{9}\selectfont\color{#2}(#3)}}}
\newcommand{\scoreup}[2]{\pairedscore{#1}{gain}{$+$#2}}
\newcommand{\scoredown}[2]{\pairedscore{#1}{loss}{$-$#2}}
\newcommand{\scoreflat}[1]{\pairedscore{#1}{black}{0.00}}
\newcommand{\avgup}[1]{{\color{teal}($+$#1)}}
\newcommand{\avgdown}[1]{{\color{red!80!black}($-$#1)}}
\newcommand{\avgflat}[1]{{(#1)}}
\fontsize{9}{10.35}\selectfont
\setlength{\abovecaptionskip}{4pt}
\caption{Five-round Pi evolution on held-out tasks. Overall and domain columns
report final scores; parentheses give percentage-point changes (RSI lift) from
each model's initial Pi harness $H_0$ (teal gains, red losses, black no change).
Overall averages the 50 held-out tasks. Cost includes search and evaluation
per held-out task, using recorded charges and estimates
(Appendix~\ref{app:main-aggregation}). Bold and \colorbox{secondcolor}{highlighted} cells mark the best value
in each column (highest final score, lowest cost).}
\label{tab:main-results}
\vspace{1pt}
\renewcommand{\arraystretch}{1.38}
\setlength{\tabcolsep}{4.1pt}
\resizebox{\textwidth}{!}{\begin{tabular}{lcccccc}
\toprule
\rowcolor{RSIstripe}
\textbf{Model} & \textbf{Overall} & \textbf{Cost} &
\textbf{Terminal} & \shortstack{\textbf{Environment}\\\textbf{Learning}} &
\textbf{SWE} & \textbf{Science} \\
\midrule
\raisebox{-0.22\height}{\includegraphics[height=1.65ex,keepaspectratio]{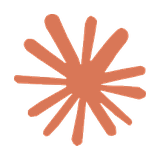}}\hspace{0.28em}Claude Opus 5
  & \cellcolor{secondcolor}\textbf{\scoreup{44.75}{8.33}}
  & \$294.30
  & \scoreup{42.22}{8.89}
  & \cellcolor{secondcolor}\textbf{\scoreup{38.05}{3.32}}
  & \cellcolor{secondcolor}\textbf{\scoreup{79.17}{12.50}}
  & \cellcolor{secondcolor}\textbf{\scoreup{33.33}{11.11}} \\
\rowcolor[HTML]{F5F8FD}\raisebox{-0.22\height}{\includegraphics[height=1.65ex,keepaspectratio]{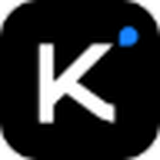}}\hspace{0.28em}Kimi K3
  & \scoreup{28.29}{7.05}
  & \$57.74
  & \scoreflat{20.00}
  & \scoreup{20.98}{10.17}
  & \scoreup{58.33}{8.33}
  & \scoreup{27.78}{11.11} \\
\raisebox{-0.22\height}{\includegraphics[height=1.65ex,keepaspectratio]{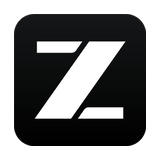}}\hspace{0.28em}GLM-5.3
  & \scoreup{34.74}{3.44}
  & \$146.77
  & \scoreflat{35.56}
  & \scoreup{22.46}{7.02}
  & \scoreflat{58.33}
  & \cellcolor{secondcolor}\textbf{\scoreup{33.33}{5.56}} \\
\rowcolor[HTML]{F5F8FD}\raisebox{-0.22\height}{\includegraphics[height=1.65ex,keepaspectratio]{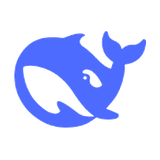}}\hspace{0.28em}DeepSeek V4 Pro
  & \scoreup{34.56}{2.67}
  & \cellcolor{secondcolor}\textbf{\$26.71}
  & \scoreup{42.22}{8.89}
  & \scoreflat{21.86}
  & \scoreflat{50.00}
  & \scoreflat{30.56} \\
\raisebox{-0.22\height}{\includegraphics[height=1.65ex,keepaspectratio]{asset03.png}}\hspace{0.28em}Claude Opus 4.8
  & \scoreup{35.61}{2.44}
  & \$154.12
  & \scoreflat{28.89}
  & \scoredown{29.82}{0.76}
  & \scoreflat{70.83}
  & \scoreup{27.78}{11.11} \\
\rowcolor[HTML]{F5F8FD}\raisebox{-0.22\height}{\includegraphics[height=1.65ex,keepaspectratio]{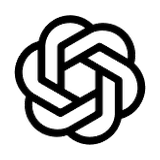}}\hspace{0.28em}GPT-5.6-Sol
  & \scoreup{33.17}{1.78}
  & \$61.82
  & \cellcolor{secondcolor}\textbf{\scoreup{53.33}{2.22}}
  & \scoredown{26.12}{0.74}
  & \scoreup{54.17}{4.17}
  & \scoreup{2.78}{2.78} \\
\raisebox{-0.22\height}{\includegraphics[height=1.65ex,keepaspectratio]{asset07.png}}\hspace{0.28em}GPT-5.5
  & \scoreup{29.91}{0.55}
  & \$103.72
  & \scoreup{46.67}{4.44}
  & \scoredown{26.38}{0.40}
  & \scoreup{45.83}{8.33}
  & \scoredown{2.78}{8.33} \\
\bottomrule
\end{tabular}
}
\end{table*}

All seven models obtain positive task-weighted RSI lift on the 50 held-out
tasks after five rounds of harness revision (Table~\ref{tab:main-results}).
Because each model--domain cell comes from one five-round search trajectory,
these values are point estimates of the observed searches rather than
multi-search expectations (Section~\ref{sec:limitations}). Mean RSI lift
across models is $+3.75$~pp. Resampling the seven models with all four runs
per model gives a central 95\% bootstrap range of $+1.93$ to $+5.80$~pp for
the mean, while leave-one-domain-out checks show that Claude Opus 5, Kimi K3,
GLM-5.3, and GPT-5.6-Sol stay positive under every single-domain omission
whereas smaller aggregate lifts depend on the domain mix
(Appendix~\ref{app:lift-sensitivity}, Table~\ref{tab:leave-one-domain-out}).

Claude Opus 5 gains the most ($36.42\rightarrow44.75$, $+8.33$~pp)
and is the only model to improve in all four domains. Kimi K3 improves
in three domains and gains $7.05$~pp overall. The cost per held-out task averages
\$57.74 for Kimi K3 and \$294.30 for Opus 5. DeepSeek V4 Pro's
$+2.67$~pp overall gain comes entirely from Terminal.

Across the 28 model--domain runs, the initial held-out score has little
rank correlation with RSI lift (Spearman $\rho=-0.018$, two-sided
$p=0.929$, Figure~\ref{fig:rsi-vs-static-competence}). Opus 5 starts
at $66.67$ on SWE and gains $12.50$~pp, while GPT-5.5 starts at $11.11$
on Science and loses $8.33$~pp. High starting accuracy does not preclude
large harness gains, and weak baselines do not reliably find them:
self-improvement behaves separately from initial task competence.

\paragraph{Successive revisions.}
The training gate accepts 32 revisions in 140 rounds (22.9\%).
Of these, 21 are the first in their run and 11 build on an earlier
revision (Appendix~\ref{app:training-outcomes},
Table~\ref{tab:revision-chains}; Table~\ref{tab:main-accepted-rounds}
lists accepted rounds for all 28 runs). Four of the five revisions
accepted in round 5 follow an earlier acceptance.
Of the 20 runs with at least one round left after the first acceptance,
eight yield a second accepted revision and three yield a third.

On Terminal, GPT-5.6-Sol revises the same prompt twice. In round 2,
it directs the agent to preserve a verified result and repeat the
end-to-end check after any further change. In round 3, the agent finds
that two attempts at fitting a Raman spectrum assign opposite labels
to the same peaks. It keeps the earlier rule and adds a requirement
to compare at least two independent interpretations or checks against
the data.

These revisions raise the training score from $71.11$ to $73.33$ and
then to $84.44$. Opus 4.8 gains the same $13.33$~pp on the Terminal
training tasks in a single accepted revision. On held-out tasks,
GPT-5.6-Sol gains one pass in 45 rollouts ($+2.22$~pp), while Opus 4.8
ties its initial score of $28.89$.

Across domains, 16 of the 21 runs with an accepted revision improve on
held-out tasks. This includes seven of the eight runs with multiple
acceptances. The exception is GPT-5.5 on Environment Learning, which
loses $0.40$~pp (Appendix~\ref{app:training-outcomes}).

\paragraph{Comparison with a production harness.}
With GPT-5.6-Sol, evolved Pi matches or exceeds the frozen Codex reference in
three of four domains after five rounds of search
(Table~\ref{tab:frozen-reference-baselines}). Pi scores higher on
Terminal ($53.33$ vs.\ $51.11$) and Science ($2.78$ vs.\ $0.00$),
ties on SWE ($54.17$), and scores lower on Environment Learning
($26.12$ vs.\ $33.74$). Weighted across all 50 held-out tasks, however,
evolved Pi trails frozen Codex by $0.95$~pp ($33.17$ vs.\ $34.12$) because of
the Environment Learning deficit. Both the two positive domain margins
($+2.22$ and $+2.78$~pp, each corresponding to a single pass) and the
$0.95$~pp overall difference lie within single-run evaluation variability, so
neither system shows a consistent advantage here. Evolved Pi also incurs
five-round search expenditure, whereas frozen Codex pays only evaluation cost.

We also give Codex five rounds to revise its six shared-resource
modules while keeping its core code fixed. In these separate runs
with GPT-5.6-Sol, Codex gains two passes on SWE
($54.17\rightarrow62.50$), loses three on Terminal
($60.00\rightarrow53.33$), and stays at $0.00$ on Science. Codex's initial
Terminal score in this separate run ($60.00$) exceeds both its frozen
reference ($51.11$) and evolved Pi ($53.33$), reflecting the run-to-run
baseline variance discussed in Section~\ref{sec:limitations}. Five rounds
of harness search can bring a minimal open harness close to a static
production baseline on several domains, though not consistently ahead of it,
and evolving a production harness's shared resources yields mixed results.

\subsection{How Do Harness Revisions Change Agent Behavior?}
\label{sec:main-results-trajectories}

Across our trajectories, accepted edits mostly change execution control:
when the agent retries, checks its work, or stops. Concrete control-flow
guards that force retries or test reruns accompany held-out gains, whereas
open-ended verification prompts leave the checking rule to the agent and can clear the training gate without transferring.

Appendix~\ref{case:final-state-drift} describes how Claude Opus 5 revises
the Agent Loop and Harness Runtime in an auxiliary Terminal run on
\texttt{configure-git-webserver}.

\begin{figure}[!t]
  \centering
  \includegraphics[width=\textwidth]{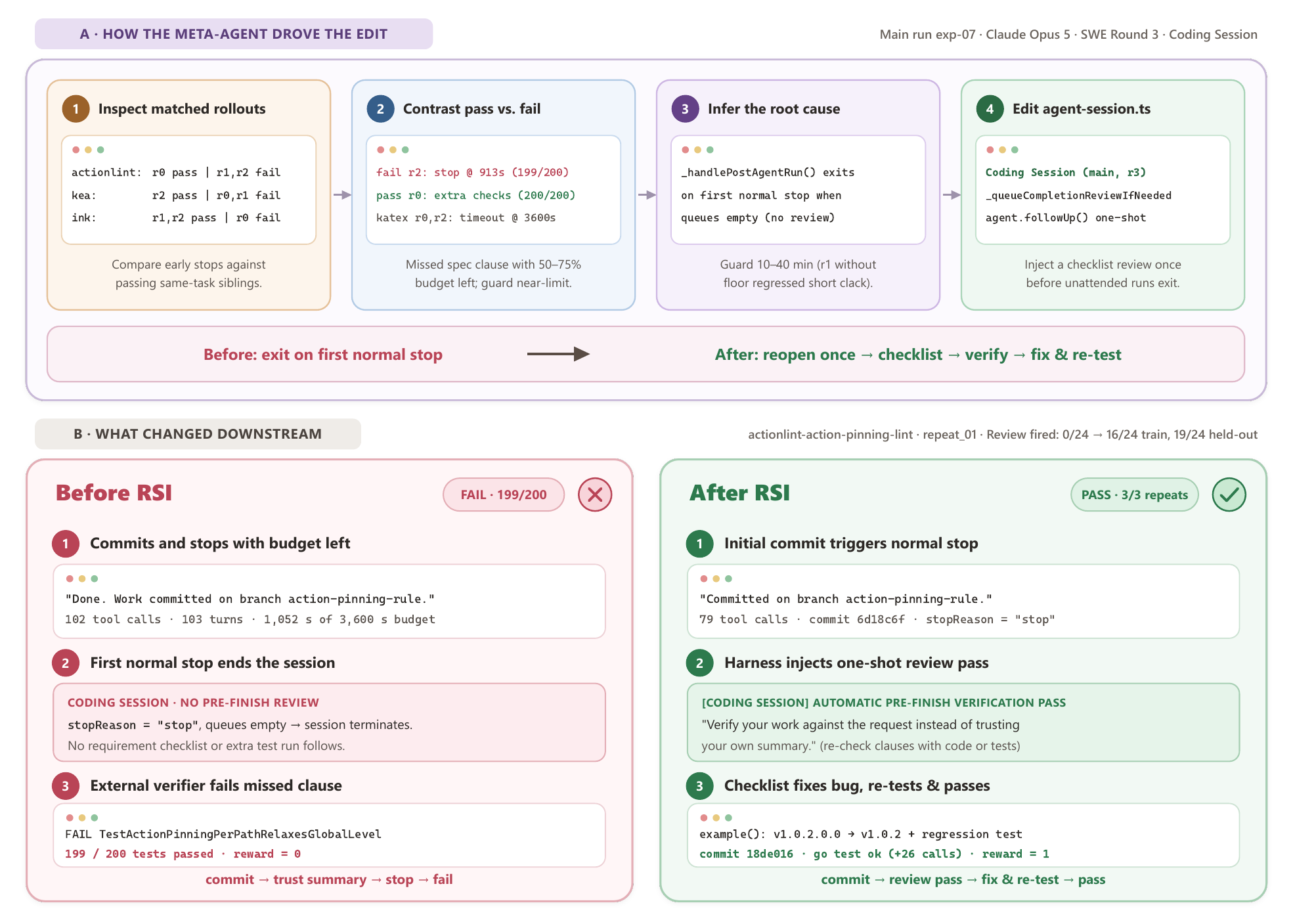}
  \caption{An accepted Claude Opus 5 \emph{Coding Session} revision from the
  main SWE run (\texttt{exp-07}, round 3).
  \textbf{(A)}~The meta-agent compares mixed-outcome training rollouts that
  stop early with unused budget against passing siblings and adds a guarded
  (10--40~min) one-shot pre-finish review to \texttt{agent-session.ts}.
  \textbf{(B)}~On \texttt{actionlint-action-pinning-lint} (\texttt{repeat\_01}),
  the baseline exits after its first commit and fails one test
  (\texttt{199/200}); the revised harness injects the review pass after the
  initial commit (\texttt{6d18c6f}), during which the agent catches and fixes
  a version-suggestion bug (\texttt{v1.0.2.0.0}$\rightarrow$\texttt{v1.0.2}),
  re-verifies clauses, commits \texttt{18de016}, and passes (task $1/3\rightarrow 3/3$;
  held-out SWE $16/24\rightarrow 19/24$).}
  \label{fig:opus5-swe-r3-completion-review}
\end{figure}

\paragraph{Reopening a completed task.}
In round 3 on SWE, Opus 5 edits the Coding Session module
(\texttt{agent-session.ts}; Figure~\ref{fig:opus5-swe-r3-completion-review}).
After a successful tool call and a normal stop, the revised
harness can reopen the session once. It asks the agent to list the
original requirements and verify each one by inspecting the code or
running a command. The request appears in 16 of 24 training rollouts
of the accepted candidate and 19 of 24 held-out rollouts of the final
harness.

On Actionlint, the agent has already committed its changes when the
request arrives. Reviewing the requirements one at a time reveals that
the code appends a redundant suffix to complete version numbers. The
agent corrects the error and reruns the tests.

Actionlint gains two passes and the atomic signal selectors task gains one.
Clack and Ink each lose one pass, even though the review request reaches
every Ink rollout. The revision clears the gate with a net gain of just one
training pass ($14/24\rightarrow15/24$) because two tasks improve and
neither loss triggers the regression veto. On the eight held-out tasks,
four gain passes, one loses passes, and three stay unchanged, bringing
the total from $16/24$ to $19/24$
(Appendix~\ref{app:opus5-swe-trajectory}).

\paragraph{Choosing what to verify.}
On Science, GPT-5.5's round-4 edit to the Prompt Loader
(\texttt{system-prompt.ts}) asks the agent to validate the meaning of
its predictions. The agent chooses the checks. On \texttt{sab\_41},
it verifies that each output has 55 rows, a label column, and only
permitted labels. It prints \texttt{semantic validation passed}.
Any permutation of the predictions across rows would pass the same
checks. On \texttt{sab\_5}, the agent also verifies the row order.
Both rollouts receive zero reward from the external verifier.

Training passes rise from $4/36$ to $6/36$. Three tasks gain one
pass each, while \texttt{sab\_16}, one of the tasks that motivated the
edit, loses its only pass. Held-out passes fall from $4/36$ to $1/36$.
The agent loses two passes on \texttt{sab\_41} and its only pass on
\texttt{sab\_5}. The remaining ten tasks stay at zero
(Appendix~\ref{app:gpt55-science-trajectory}).

\paragraph{Revising under an inherited rule.}
The same code that runs during task execution can also intervene while
the agent proposes its next edit. In round 1 of Environment Learning,
Kimi K3 adds a reminder to continue when a turn ends without a tool call.
The agent receives its own reminder while proposing edits in rounds 2,
3, and 5. In round 2 it replies with text and the proposal is rejected.
In round 3 it checks its diff after the reminder. In round 5 it reads
the candidate's self-check result. Both later proposals pass the gate.
The resulting harness gains $10.17$~pp on held-out tasks
(Appendix~\ref{app:proposer-trace}). In this run, the inherited rule acts
on both sides of the loop, shaping how the agent verifies its own later
proposals as well as how it solves tasks.

\FloatBarrier
\subsection{Do Harness Gains Transfer Across Domains?}
\label{sec:generalization}

\begin{figure*}[t]
\centering
\includegraphics[width=\textwidth]{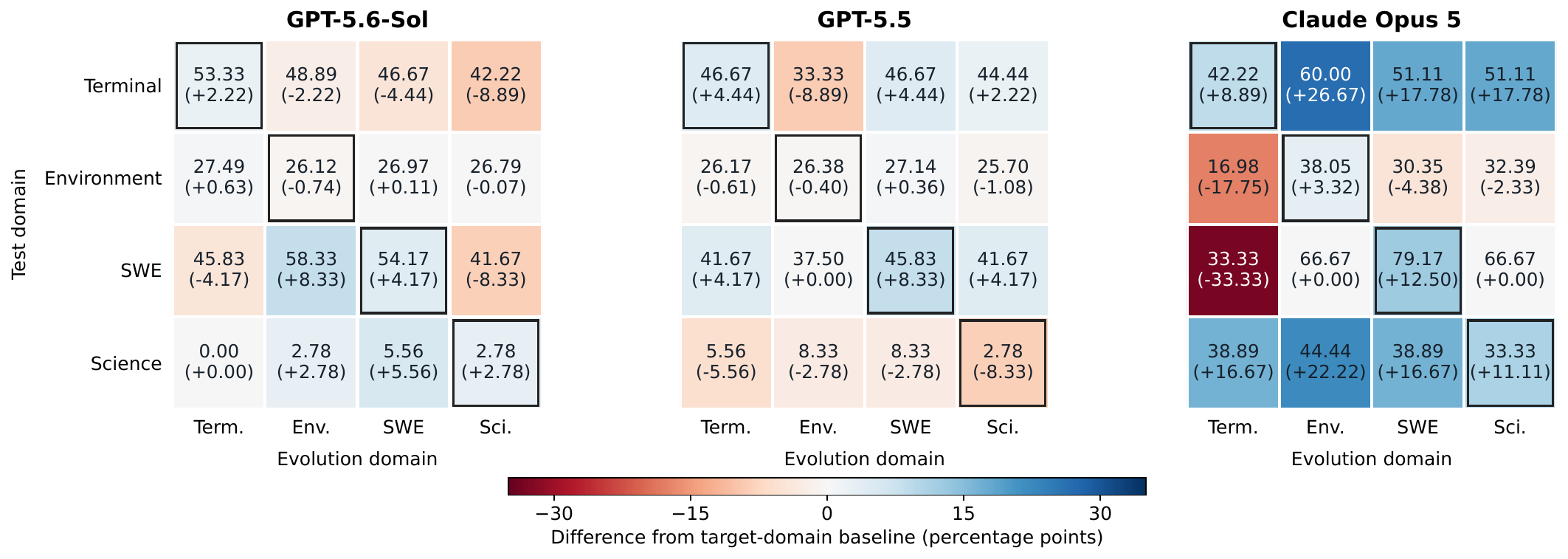}
\caption{Cross-domain transfer after five rounds of harness evolution.
Columns denote the evolution domain and rows the held-out test domain.
Each cell reports the test score (\%) and the change from the corresponding
main run's initial Pi score in percentage points. Each row uses one
baseline for all four cells. Blue indicates gains and red indicates losses.
Outlined diagonal cells correspond to in-domain evolution.}
\label{fig:cross-domain-heatmap}
\end{figure*}

For GPT-5.6-Sol, GPT-5.5, and Claude Opus 5, we evolve a harness for five
rounds in each source domain and evaluate it on all four domains without
further revision.
Off-diagonal cells in Figure~\ref{fig:cross-domain-heatmap} show performance
on a different domain. We summarize cross-domain lift using
\begin{equation}
G_m(\mathcal D)=
\frac{1}{|\mathcal D|(|\mathcal D|-1)}
\sum_{t\in\mathcal D}
\sum_{s\in\mathcal D\setminus\{t\}}
\left(S_{t,s}^{(m)}-b_t^{(m)}\right),
\label{eq:cross-domain-gain}
\end{equation}
where $S_{t,s}^{(m)}\in[0,100]$ is the target score (Equation~\ref{eq:aggregate-score}) after evolution on source $s$, and $b_t^{(m)}\in[0,100]$ is the unevolved target baseline, so $G_m$ is the mean cross-domain change in percentage points.

Cross-domain transfer is uneven and rarely positive on average. Across the
12 directed transfers, Claude Opus 5 gains $5.00$~pp on
average (Table~\ref{tab:cross-domain-coefficients}), with six gains, four
declines, and two ties. GPT-5.6-Sol and GPT-5.5 each score higher in five
transfers, lower in six, and the same in one. Their mean changes are
$-0.89$ and $-0.53$~pp, respectively.

For GPT-5.6-Sol, the mean transfer is negative, yet a harness evolved
in another domain earns the highest score on three of four targets.
The best source is Environment Learning for SWE, SWE for Science,
and Terminal for Environment Learning. On SWE, for example, the
Environment Learning harness scores $58.33$, one pass ahead of the
SWE harness ($54.17$) across 24 rollouts.

For Opus 5, evolution on Environment Learning yields the highest
score on both Terminal ($60.00$ vs.\ $42.22$ for in-domain evolution)
and Science ($44.44$ vs.\ $33.33$). All three outside sources beat
in-domain evolution on Terminal. Relative to the initial harness on
each target, transferring from Environment Learning to Terminal gains
$26.67$~pp, while the reverse direction loses $17.75$~pp.
Because Opus 5's main-run Terminal initial score ($33.33\%$) is lower than
in independent runs ($46.67\%$--$66.67\%$,
Table~\ref{tab:single-surface-paired-endpoints}), and all three
Terminal-targeted transfers share that baseline, these Terminal transfer
deltas reflect baseline variance as well as transfer: omitting the three
Terminal-targeted cells shifts Opus 5's mean off-diagonal change from
$+5.00$~pp to $-0.25$~pp (Appendix~\ref{app:cross-domain-diagnostics}).
Once baseline variance on Opus 5's Terminal row is set aside, average
off-diagonal transfer is slightly negative for all three models, yet
in-domain evolution is still not a consistent upper bound on target
performance.

CodeI/O shows that training on code-derived examples can improve non-code
reasoning~\citep{li2025codei}. GURU and Transfer-Aware Curriculum find
that post-training gains vary across domains~\citep{cheng2026revisiting,yang2026transferability}.
In \benchmark{}, transfer from SWE to Science varies even with the source
and target fixed. Opus 5 gains $16.67$~pp and GPT-5.6-Sol gains
$5.56$~pp, while GPT-5.5 loses $2.78$~pp. Even for a fixed coding source
and scientific target, whether a harness transfers depends on the model
rather than the domain pair alone.

\subsection{Which Harness Changes Help?}
\label{sec:module-editing}

Across the 28 main runs, agents edit 11 of the 18 available modules.
We identify the modules from the files changed in each round. A single
revision can touch several modules. Agents edit Tool Runtime most often
(37 rounds), while Coding Session has the highest acceptance rate
(9/17, 52.9\%). Agent Loop and Prompt each appear in 23 rounds, with
three and seven accepted revisions, respectively
(Figure~\ref{fig:module-edit-current}).

To compare the two kinds of edits in
Section~\ref{sec:main-results-trajectories}, we group runs by the full
set of modules changed in their accepted revisions
(Appendix~\ref{app:module-edit-statistics}). In nine runs, all accepted
edits are confined to Agent Loop, Coding Session, or Tool Runtime.
All nine improve on held-out tasks (mean $+8.14$~pp). In six runs, the
edits are confined to Prompt or Prompt Loader. Four improve, with a mean
lift of $+1.87$~pp across all six. On Science, both Opus 4.8 and
GPT-5.5 edit Prompt Loader, yet Opus 4.8 gains $11.11$~pp and GPT-5.5
loses $8.33$~pp. Accepted execution-module edits align with more consistent
held-out gains than prompt-only edits, while edits to the same prompt module
can still point in opposite directions across models.

\paragraph{Restricting the editable modules.}
In the main runs, agents choose their own edit targets. To test how
each model fares with the same options, we run four models on the same
Terminal tasks, allowing edits to one of eight surfaces at a time (Table~\ref{tab:selected-single-surface-results}). Each run lasts
five rounds. We measure lift against the initial score of that run
(Table~\ref{tab:single-surface-paired-endpoints} in
Appendix~\ref{app:single-surface-diagnostics}).

Prompt yields the largest gain for Opus 5 ($+15.56$~pp) and a loss
for DeepSeek V4 Pro ($-4.44$~pp). DeepSeek V4 Pro gains the most
with Tool Runtime or Observation ($+6.67$~pp each). Its Observation
and Context + Extension runs start from the same score of $35.56$
and finish at $42.22$ and $22.22$, respectively. No single surface helps
across all four models; the module that delivers one model's best gain can
hurt another.

\begin{table}[!t]
\centering
\footnotesize
\definecolor{secondcolor}{HTML}{E0EDFC}
\newcommand{\ssup}[1]{\textcolor{teal}{$+$#1}}
\newcommand{\ssdown}[1]{\textcolor{red!80!black}{$-$#1}}
\newcommand{\ssflat}{0.00}
\caption{Terminal single-surface results after five training-selected rounds.
Values are paired within-run held-out RSI lifts ($S(H_5)-S(H_0)$, in percentage
points) relative to each run's own initial harness $H_0$ (teal gains, red
losses, black no change). Runs with no accepted revision or with unchanged
held-out score are reported as $0.00$. Bold and
\colorbox{secondcolor}{highlighted} cells mark the highest lift in each column.
Full initial and final scores appear in
Table~\ref{tab:single-surface-paired-endpoints} in
Appendix~\ref{app:single-surface-diagnostics}.}
\label{tab:selected-single-surface-results}
\vspace{3pt}
\renewcommand{\arraystretch}{1.25}
\setlength{\tabcolsep}{7pt}
\begin{tabularx}{\textwidth}{Xcccc}
\toprule
\textbf{Editable module}
  & \raisebox{-0.22\height}{\includegraphics[height=1.65ex,keepaspectratio]{asset07.png}}\hspace{0.28em}\textbf{GPT-5.6-Sol}
  & \raisebox{-0.22\height}{\includegraphics[height=1.65ex,keepaspectratio]{asset03.png}}\hspace{0.28em}\textbf{Claude Opus 5}
  & \raisebox{-0.22\height}{\includegraphics[height=1.65ex,keepaspectratio]{asset05.png}}\hspace{0.28em}\textbf{GLM-5.3}
  & \raisebox{-0.22\height}{\includegraphics[height=1.65ex,keepaspectratio]{asset06.png}}\hspace{0.28em}\textbf{DeepSeek V4 Pro} \\
\midrule
Prompt & \ssflat & \cellcolor{secondcolor}\textbf{\ssup{15.56}} & \ssflat & \ssdown{4.44} \\
Agent Loop & \ssflat & \ssdown{6.67} & \ssup{8.89} & \ssflat \\
Tool Runtime & \ssdown{6.67} & \ssflat & \ssflat & \cellcolor{secondcolor}\textbf{\ssup{6.67}} \\
Observation & \ssflat & \ssup{4.44} & \ssflat & \cellcolor{secondcolor}\textbf{\ssup{6.67}} \\
Context + Extension & \ssflat & \ssdown{4.44} & \ssflat & \ssdown{13.33} \\
Compaction & \cellcolor{secondcolor}\textbf{\ssup{2.22}} & \ssdown{6.67} & \ssflat & \ssflat \\
Skills + Skill Loader & \ssdown{2.22} & \ssdown{2.22} & \cellcolor{secondcolor}\textbf{\ssup{13.33}} & \ssdown{2.22} \\
Hooks & \cellcolor{secondcolor}\textbf{\ssup{2.22}} & \ssdown{6.67} & \ssflat & \ssflat \\
\bottomrule
\end{tabularx}
\end{table}

\paragraph{Where agents choose to search.}
None of the seven models edits Observation in the unrestricted
Terminal runs (Figure~\ref{fig:terminal-module-frequency-current}).
The only three Observation edits in the main study come from SWE
and Science, and the gate rejects all three. On Terminal, the
Observation-only run matches DeepSeek V4 Pro's best lift and gives
Opus 5 its second-largest gain ($+4.44$~pp).

GPT-5.6-Sol edits Prompt in three of five unrestricted Terminal
rounds, including both accepted revisions described in
Section~\ref{sec:main-results}. In the Prompt-only run, the gate
accepts no revision. Hooks and Compaction each yield $+2.22$~pp
in separate runs. GLM-5.3 targets Agent Loop in
four of five rounds. Restricting edits to Agent Loop yields $+8.89$~pp,
while Skills and Skill Loader together yield $+13.33$~pp. The other
three models each lose $2.22$~pp with Skills and Skill Loader. Where models
spend their edits in unrestricted search does not reliably match the
surfaces that yield their largest held-out gains.

\subsection{Does Improvement Continue Over More Rounds?}
\label{sec:horizon}

In both 30-round Terminal runs, the last 26 rounds produce no accepted
revision. We initialize these runs independently of the five-round
experiments and keep the same tasks, per-round budgets, and training
gate (Appendix~\ref{app:long-horizon-diagnostics}). GPT-5.6-Sol accepts
revisions in rounds 3 and 4. Its training score rises from $71.11\%$ to
$80.00\%$ and its held-out score from $48.89$ to $53.33$ ($+4.44$~pp).
Claude Opus 5 retains its initial harness throughout and scores $66.67$
on held-out tasks. The two runs cost \$937 and \$1,319, respectively.

The score cached in round 4 sets the threshold for all 26 subsequent
GPT-5.6-Sol proposals. With 36 of 45 training rollouts already passing,
a candidate needs at least 37 passes to raise the mean. Nine candidates
fail the initial screen, which uses one rollout per task. Of the 17
that receive a full evaluation, three match the incumbent's 36 passes
and 14 fall short (Table~\ref{tab:terminal-gpt56sol-30-rounds}).

For 12 of the 17 candidates, the gate records a severe regression on a
previously solved task as the first reason for rejection. These include
two of the three ties, where gains elsewhere offset the lost passes.
The remaining decisions cite no increase in the mean (four candidates)
or too few improved tasks (one). Simply running more rounds under the
current proposal and gating rules stalls once training performance is
already high: a cached incumbent threshold and strict regression veto block
most later candidates rather than turning extra search budget into further
gains.

\subsection{How Do Harness RSI and Post-Training Compare in Cost?}
\label{sec:posttraining-comparison}

We compare the cost of five RSI rounds on Terminal and SWE with the
estimated compute cost of one epoch of weight updates over 284.25M
tokens (Table~\ref{tab:rsi-vs-posttrain}). RSI costs include search,
task execution, and held-out evaluation. Across the 39B--300B active
parameter scenarios, the update estimate falls below the
RSI cost for four models and exceeds it for three. The ratio ranges
from $0.04\times$ for GLM-5.3 to $4.03\times$ for DeepSeek V4 Pro.

For GPT-5.6-Sol, the two costs are close. Five rounds cost \$1,369
and yield a task-weighted held-out gain of $2.90$~pp. Assuming 300B
active parameters, we estimate the weight update alone at \$1,401.

Generating the training trajectories can cost more than the update.
The frozen Codex reference costs \$47 for 45 Terminal rollouts and
\$97 for 24 SWE rollouts. At those rates, generating a full-benchmark proxy
of 1,780 Terminal trajectories (scaled from the 89-task Terminal-Bench 2.0
registry, whereas our curated Terminal split draws from Terminal-Bench 2.1)
and 2,260 SWE trajectories (from 113 DeepSWE tasks) would cost an additional
\$10,993 before filtering and validation. Against update compute alone,
five-round harness RSI sits in a similar cost range for large
active-parameter models and varies across model sizes; once rollout
generation is included for GPT-5.6-Sol, however, the data-generation proxy
alone (\$10,993) is roughly an order of magnitude above five-round RSI spend
(\$1,369).
Appendix~\ref{app:adaptation-cost} gives the full assumptions and
a separate hypothetical 10T scenario (Table~\ref{tab:rsi-vs-posttrain-10t}).

\FloatBarrier
\section{Conclusion}
We introduced \benchmark{} to test whether agents can improve the
harnesses they use to solve tasks and propose further revisions.
With model weights fixed, all seven models obtain positive overall
held-out point estimates across our 28 single-search five-round runs.
Claude Opus 5 gains $8.33$~pp and improves in all four domains.

Held-out gains vary by model and target domain.
With edits restricted to Prompt on Terminal, Opus 5 improves and DeepSeek
V4 Pro regresses. In cross-domain transfer, a harness evolved in one domain
can help one target while harming another, and aggregate transfer means
remain sensitive to shared target-domain baselines.

Agents also build on their own revisions. In seven of the eight runs
with multiple accepted edits, the final harness outperforms the initial
one on held-out tasks. In the two 30-round Terminal searches, the
gate accepts no further revisions after round 4.

Future work can test how often these gains recur across independent
searches, compare candidates with freshly evaluated incumbents, and
measure held-out gains from harness evolution and weight updates under
matched budgets.
\section{Limitations}
\label{sec:limitations}

\medskip\noindent \textbf{Attribution.}
Traces show when inherited code runs during execution and proposal generation
(Appendix~\ref{app:proposer-trace}). Without a fixed-$H_0$ proposer control
or held-out evaluation of intermediate checkpoints, our results do not
isolate proposer evolution from non-recursive search.

\medskip\noindent \textbf{Search and evaluation variability.}
Table~\ref{tab:main-results} reflects one five-round search per model--domain
pair, and Overall aggregates four domain-evolved harnesses. Fixed-harness scores do not establish
how consistently a new search will improve the harness.
Opus 5's initial Terminal score is $33.33$ in the main run versus
$46.67$--$66.67$ in independent runs
(Table~\ref{tab:single-surface-paired-endpoints}). With 8--15 held-out tasks
per domain ($0.67$~pp overall per SWE pass), small differences are not stable
rankings. Cached training scores can also impede later acceptances without
incumbent re-evaluation.

\FloatBarrier

\begingroup
\setlength{\bibsep}{3pt plus 1pt minus 1pt}
\bibliography{iclr2027_conference}
\bibliographystyle{iclr2027_conference}
\endgroup

\clearpage
\appendix
\raggedbottom
\section{Benchmark Construction and Task Inventory}
\label{app:task-inventory}

We split 100 tasks into disjoint sets of 50 training and 50 held-out tasks,
with equal training and test counts within each domain
(Figure~\ref{fig:artifact-benchmark-landscape}).

\subsection{Benchmark Curation}
\label{app:benchmark-curation}

\paragraph{Terminal.}
We exclude the over-budget task \nolinkurl{terminal-bench-build-pov-ray},
seven multimodal tasks and 34 tasks always solved by GLM-5.2 with Pi.
Each split contains 10, 3 and 2 tasks with zero, one and two screening
successes, respectively.

\paragraph{Environment Learning.}
We preserve the original EdgeBench split assignments. Of 46 tasks, we
exclude seven with a mean GLM-5.2 score of zero and four with a perfect
score. We retain the 15 highest-scoring remaining tasks in each split.

\paragraph{SWE.}
We screen 50 of the 113 DeepSWE tasks with GPT-5.6-Sol and DeepSeek V4 Pro
using Pi. We retain the 30 tasks on which neither model achieves a perfect
score. We use the first eight entries in each frozen split. No repository
appears in both splits.

\paragraph{Science.}
GLM-5.2 with Claude Code solves eight of 33 tasks on every attempt.
We remove those tasks and omit \nolinkurl{scienceagentbench-sab_85} for
balance. Each split contains nine tasks with no successes, two with one
success and one with two successes.

\begin{figure}[!htbp]
  \centering
  \begingroup
\small
\setlength{\tabcolsep}{5pt}
\renewcommand{\arraystretch}{1.15}
\begin{tabularx}{\linewidth}{@{}>{\raggedright\arraybackslash}X@{}}
\toprule
\textbf{1. Check task requirements}\\
Exclude Terminal tasks with unsupported inputs or excessive runtime.\\
\midrule
\textbf{2. Apply domain-specific screening}\\
Select by difficulty within each domain and keep SWE repositories disjoint.\\
\midrule
\textbf{3. Freeze disjoint training and held-out sets}\\
\bottomrule
\end{tabularx}
\smallskip
\begin{tabularx}{\linewidth}{@{}>{\raggedright\arraybackslash}Xrrr@{}}
\toprule
\textbf{Domain} & \textbf{Train} & \textbf{Test} & \textbf{Total}\\
\midrule
Terminal & 15 & 15 & 30\\
Environment Learning & 15 & 15 & 30\\
SWE & 8 & 8 & 16\\
Science & 12 & 12 & 24\\
\midrule
\textbf{Total} & \textbf{50} & \textbf{50} & \textbf{100}\\
\bottomrule
\end{tabularx}
\endgroup\space
  \caption{Task screening and final splits across the four \benchmark{} domains.}
  \label{fig:artifact-benchmark-landscape}
\end{figure}

\subsection{Task Inventory}

Table~\ref{tab:benchmark-source-map} lists the task sources and split sizes.

\begin{table}[p]
\centering
\small
\setlength{\tabcolsep}{5pt}
\caption{Mapping from \benchmark{} domains to their upstream benchmarks and
split sizes.}
\label{tab:benchmark-source-map}
\begin{tabular}{@{}l l r r@{}}
\toprule
\benchmark{} domain & Upstream benchmark & Train & Test \\
\midrule
Terminal & Terminal-Bench 2.1 & 15 & 15 \\
Environment Learning & EdgeBench & 15 & 15 \\
SWE & DeepSWE & 8 & 8 \\
Science & ScienceAgentBench & 12 & 12 \\
\midrule
Total & & 50 & 50 \\
\bottomrule
\end{tabular}
\end{table}

Terminal uses task packages from Terminal-Bench 2.1. Environment Learning uses
EdgeBench tasks~\citep{zhu2026edgebench} evaluated under EdgeBench's native
SForge environment and scoring semantics. SWE is drawn from DeepSWE repository-editing tasks that pass our feasibility and difficulty filters. Science uses the \texttt{scienceagentbench/scienceagentbench} release of ScienceAgentBench. In all cases, the original task environment and verifier are retained. Table~\ref{tab:complete-task-inventory} lists all 100 selected task identifiers and their frozen train/test split assignments.

\begin{table}[p]
\centering
\definecolor{secondcolor}{HTML}{E0EDFC}
\caption{Complete inventory of the 100 selected tasks, grouped by \benchmark{}
domain and paired by frozen train and held-out test splits (50 train, 50 test).
Task identifiers are the identifiers used by their upstream benchmark packages.}
\label{tab:complete-task-inventory}
\vspace{3pt}
{\fontsize{6.0}{7.4}\selectfont
\renewcommand{\arraystretch}{1.08}
\setlength{\tabcolsep}{3.5pt}
\begin{tabularx}{\textwidth}{r >{\raggedright\arraybackslash}X | >{\raggedright\arraybackslash}X}
\toprule
\textbf{\#} & \textbf{Train split (50 tasks)} & \textbf{Test split (50 tasks)} \\
\midrule
\rowcolor{secondcolor}\multicolumn{3}{l}{\textbf{Terminal}\enspace\textcolor{black!65}{(Terminal-Bench 2.1; 15 train, 15 test)}} \\
\midrule
\textcolor{black!55}{1} & \nolinkurl{terminal-bench-adaptive-rejection-sampler} & \nolinkurl{terminal-bench-dna-insert} \\
\rowcolor{RSIstripe}\textcolor{black!55}{2} & \nolinkurl{terminal-bench-cobol-modernization} & \nolinkurl{terminal-bench-filter-js-from-html} \\
\textcolor{black!55}{3} & \nolinkurl{terminal-bench-configure-git-webserver} & \nolinkurl{terminal-bench-merge-diff-arc-agi-task} \\
\rowcolor{RSIstripe}\textcolor{black!55}{4} & \nolinkurl{terminal-bench-gcode-to-text} & \nolinkurl{terminal-bench-db-wal-recovery} \\
\textcolor{black!55}{5} & \nolinkurl{terminal-bench-largest-eigenval} & \nolinkurl{terminal-bench-dna-assembly} \\
\rowcolor{RSIstripe}\textcolor{black!55}{6} & \nolinkurl{terminal-bench-model-extraction-relu-logits} & \nolinkurl{terminal-bench-extract-elf} \\
\textcolor{black!55}{7} & \nolinkurl{terminal-bench-qemu-alpine-ssh} & \nolinkurl{terminal-bench-make-doom-for-mips} \\
\rowcolor{RSIstripe}\textcolor{black!55}{8} & \nolinkurl{terminal-bench-raman-fitting} & \nolinkurl{terminal-bench-cancel-async-tasks} \\
\textcolor{black!55}{9} & \nolinkurl{terminal-bench-sanitize-git-repo} & \nolinkurl{terminal-bench-pytorch-model-cli} \\
\rowcolor{RSIstripe}\textcolor{black!55}{10} & \nolinkurl{terminal-bench-write-compressor} & \nolinkurl{terminal-bench-qemu-startup} \\
\textcolor{black!55}{11} & \nolinkurl{terminal-bench-build-cython-ext} & \nolinkurl{terminal-bench-query-optimize} \\
\rowcolor{RSIstripe}\textcolor{black!55}{12} & \nolinkurl{terminal-bench-tune-mjcf} & \nolinkurl{terminal-bench-rstan-to-pystan} \\
\textcolor{black!55}{13} & \nolinkurl{terminal-bench-headless-terminal} & \nolinkurl{terminal-bench-gpt2-codegolf} \\
\rowcolor{RSIstripe}\textcolor{black!55}{14} & \nolinkurl{terminal-bench-make-mips-interpreter} & \nolinkurl{terminal-bench-llm-inference-batching-scheduler} \\
\textcolor{black!55}{15} & \nolinkurl{terminal-bench-regex-log} & \nolinkurl{terminal-bench-mailman} \\
\midrule
\rowcolor{secondcolor}\multicolumn{3}{l}{\textbf{Environment Learning}\enspace\textcolor{black!65}{(EdgeBench; 15 train, 15 test)}} \\
\midrule
\textcolor{black!55}{1} & \nolinkurl{edgebench-ad_placement_optimization} & \nolinkurl{edgebench-apple_incremental_game} \\
\rowcolor{RSIstripe}\textcolor{black!55}{2} & \nolinkurl{edgebench-ann_vector_search_qps} & \nolinkurl{edgebench-arc_compiler_runtime} \\
\textcolor{black!55}{3} & \nolinkurl{edgebench-dcss_dungeon_ai} & \nolinkurl{edgebench-combinatorial_games_formalization} \\
\rowcolor{RSIstripe}\textcolor{black!55}{4} & \nolinkurl{edgebench-exchange_core_throughput} & \nolinkurl{edgebench-lean_analysis_proofs} \\
\textcolor{black!55}{5} & \nolinkurl{edgebench-flt_regular_formalization} & \nolinkurl{edgebench-nethack_dungeon_agent} \\
\rowcolor{RSIstripe}\textcolor{black!55}{6} & \nolinkurl{edgebench-graph_node_classification} & \nolinkurl{edgebench-openrct2_theme_park_ai} \\
\textcolor{black!55}{7} & \nolinkurl{edgebench-integer_compression_codec} & \nolinkurl{edgebench-schemathesis_config_modernization} \\
\rowcolor{RSIstripe}\textcolor{black!55}{8} & \nolinkurl{edgebench-openttd_transport_ai} & \nolinkurl{edgebench-schemathesis_datagen_pipeline} \\
\textcolor{black!55}{9} & \nolinkurl{edgebench-tree_block_partitioning} & \nolinkurl{edgebench-schemathesis_reporting_observability} \\
\rowcolor{RSIstripe}\textcolor{black!55}{10} & \nolinkurl{edgebench-vehicle_routing_time_windows} & \nolinkurl{edgebench-treant_forest} \\
\textcolor{black!55}{11} & \nolinkurl{edgebench-juliet_vulnerability_analyzer} & \nolinkurl{edgebench-bipedalwalker_locomotion_rl} \\
\rowcolor{RSIstripe}\textcolor{black!55}{12} & \nolinkurl{edgebench-molecular_self_assembly} & \nolinkurl{edgebench-grid_turing_robot} \\
\textcolor{black!55}{13} & \nolinkurl{edgebench-sphere_eversion_formalization} & \nolinkurl{edgebench-order_addition_permutation_optimization} \\
\rowcolor{RSIstripe}\textcolor{black!55}{14} & \nolinkurl{edgebench-vibrating_path_graph_coloring} & \nolinkurl{edgebench-rust_multicrate_reconstruction} \\
\textcolor{black!55}{15} & \nolinkurl{edgebench-wesnoth_tactical_ai} & \nolinkurl{edgebench-triangulation_coloring_optimization} \\
\midrule
\rowcolor{secondcolor}\multicolumn{3}{l}{\textbf{SWE}\enspace\textcolor{black!65}{(DeepSWE; 8 train, 8 test)}} \\
\midrule
\textcolor{black!55}{1} & \nolinkurl{actionlint-action-pinning-lint} & \nolinkurl{kgateway-consistent-hash-policy} \\
\rowcolor{RSIstripe}\textcolor{black!55}{2} & \nolinkurl{adaptix-name-mapping-aliases} & \nolinkurl{kysely-window-grouping-helpers} \\
\textcolor{black!55}{3} & \nolinkurl{arcane-drift-detection-baselines} & \nolinkurl{langchain-request-coalescing} \\
\rowcolor{RSIstripe}\textcolor{black!55}{4} & \nolinkurl{clack-async-autocomplete-options} & \nolinkurl{onedump-dump-encryption-pipeline} \\
\textcolor{black!55}{5} & \nolinkurl{gql-incremental-graphql-delivery} & \nolinkurl{optique-conditional-option-dependencies} \\
\rowcolor{RSIstripe}\textcolor{black!55}{6} & \nolinkurl{ink-grid-box-layout} & \nolinkurl{scriggo-method-declarations} \\
\textcolor{black!55}{7} & \nolinkurl{katex-multicolumn-array-spans} & \nolinkurl{sqlfmt-create-table-ddl-formatting} \\
\rowcolor{RSIstripe}\textcolor{black!55}{8} & \nolinkurl{kea-atomic-signal-selectors} & \nolinkurl{sqlite-utils-safe-import-checkpoints} \\
\midrule
\rowcolor{secondcolor}\multicolumn{3}{l}{\textbf{Science}\enspace\textcolor{black!65}{(ScienceAgentBench; 12 train, 12 test)}} \\
\midrule
\textcolor{black!55}{1} & \nolinkurl{scienceagentbench-sab_1} & \nolinkurl{scienceagentbench-sab_13} \\
\rowcolor{RSIstripe}\textcolor{black!55}{2} & \nolinkurl{scienceagentbench-sab_101} & \nolinkurl{scienceagentbench-sab_2} \\
\textcolor{black!55}{3} & \nolinkurl{scienceagentbench-sab_15} & \nolinkurl{scienceagentbench-sab_26} \\
\rowcolor{RSIstripe}\textcolor{black!55}{4} & \nolinkurl{scienceagentbench-sab_16} & \nolinkurl{scienceagentbench-sab_41} \\
\textcolor{black!55}{5} & \nolinkurl{scienceagentbench-sab_21} & \nolinkurl{scienceagentbench-sab_53} \\
\rowcolor{RSIstripe}\textcolor{black!55}{6} & \nolinkurl{scienceagentbench-sab_29} & \nolinkurl{scienceagentbench-sab_60} \\
\textcolor{black!55}{7} & \nolinkurl{scienceagentbench-sab_35} & \nolinkurl{scienceagentbench-sab_78} \\
\rowcolor{RSIstripe}\textcolor{black!55}{8} & \nolinkurl{scienceagentbench-sab_40} & \nolinkurl{scienceagentbench-sab_92} \\
\textcolor{black!55}{9} & \nolinkurl{scienceagentbench-sab_67} & \nolinkurl{scienceagentbench-sab_22} \\
\rowcolor{RSIstripe}\textcolor{black!55}{10} & \nolinkurl{scienceagentbench-sab_18} & \nolinkurl{scienceagentbench-sab_5} \\
\textcolor{black!55}{11} & \nolinkurl{scienceagentbench-sab_34} & \nolinkurl{scienceagentbench-sab_51} \\
\rowcolor{RSIstripe}\textcolor{black!55}{12} & \nolinkurl{scienceagentbench-sab_87} & \nolinkurl{scienceagentbench-sab_58} \\
\bottomrule
\end{tabularx}\space}
\end{table}
\FloatBarrier
\section{Harness and Recursive Evaluation Protocol}
\label{app:recursive-protocol}

\benchmark{} evaluates recursive self-improvement by allowing an agent to
iteratively modify its own harness while keeping the underlying model and
evaluation environment fixed. The protocol separates the self-improving
agent from an external evaluation controller. At each round, the agent
executes training tasks using its current harness and then proposes revisions
to that same harness based on execution trajectories and previous revision
outcomes. The external controller independently validates, evaluates, and
selects the revisions to be carried forward.

This section specifies what the agent may edit, how revisions are evaluated
and selected, and what state is carried into the next round.

\subsection{Editable Surface and Module Inventory}
\label{app:harness-editable-surface}

The editable surface is organized into two layers. The first comprises six
shared-resource modules common to agent harnesses: Prompt, Rules, Skills,
Hooks, MCP, and Workflow. The second comprises twelve core-source modules
specific to Pi v0.82.1. Table~\ref{tab:module-attribution} summarizes the
responsibilities and associated file paths of each module. The model weights,
benchmark tasks and splits, official verifiers, sandbox images, permissions,
and controller-side budgets lie outside this boundary.

Module attribution is determined by the files modified in a revision. At run
initialization, the path patterns are expanded against the pinned source
tree. Each editable file must have exactly one owner. Paths with multiple
owners, no owner, or locations outside the editable boundary fail the
structural check. Module names supplied by the reviser do not override the
module assignment determined from its Git diff. The table provides a high-level
summary of path families, while exact file ownership is determined by the
registry expanded at run initialization.

Candidate checks test different requirements: structural checks enforce the
editable boundary, build and cold-start checks test whether the revised
program can run, and loader checks test whether the candidate is loaded.
Source manifests, hashes, and diffs identify the version being evaluated.
These checks precede full training-task evaluation.

\begingroup
  \let\appendixoldtable\table
  \let\endappendixoldtable\endtable
  \renewenvironment{table}[1][]{\appendixoldtable[!htb]}{\endappendixoldtable}
  \renewenvironment{table*}[1][]{\appendixoldtable[!htb]}{\endtable}
  
\begin{table*}[t]
\centering
\scriptsize
\setlength{\tabcolsep}{3.2pt}
\renewcommand{\arraystretch}{1.08}
\caption{Editable harness modules and representative file paths.}
\label{tab:module-attribution}
\begin{tabularx}{\textwidth}{@{}l l >{\raggedright\arraybackslash}X >{\raggedright\arraybackslash}X@{}}
\toprule
\textbf{Layer} & \textbf{Module} & \textbf{Responsibilities}
& \textbf{Representative file paths} \\
\midrule
\rowcolor{RSIProductionBand}\multicolumn{4}{l}{\textbf{Layer 1: shared project resources (6 modules)}} \\
L1 & Prompt & Project-level instructions and persistent system guidance
& \nolinkurl{CLAUDE.md}; \nolinkurl{AGENTS.md}; \nolinkurl{.pi/APPEND_SYSTEM.md} \\
\rowcolor{RSIRowBlue}L1 & Rules & Composable policies, constraints, and scoped instructions
& \nolinkurl{.pi/rules/**} \\
L1 & Skills & Reusable domain procedures and packaged knowledge
& \nolinkurl{.agents/skills/**}; \nolinkurl{.pi/skills/**} \\
\rowcolor{RSIRowBlue}L1 & Hooks & Lifecycle-triggered scripts and event handlers
& \nolinkurl{.pi/hooks/**} \\
L1 & MCP & External tool and service-adapter configuration
& MCP configuration paths \\
\rowcolor{RSIRowBlue}L1 & Workflow & Agent roles, commands, prompts, and orchestration
& \nolinkurl{agents/**}; \nolinkurl{commands/**}; \nolinkurl{prompts/**} \\
\midrule
\rowcolor{RSIMinimalBand}\multicolumn{4}{l}{\textbf{Layer 2: Pi core source (12 path-owned modules)}} \\
L2 & Agent Loop & Turn loop, tool-call cycles, stopping, cancellation, and retry
& \nolinkurl{agent-loop.ts}; \nolinkurl{agent.ts}; \nolinkurl{stream-fn.ts} \\
\rowcolor{RSIRowBlue}L2 & Harness Runtime & Harness assembly, dependency binding, and environment lifecycle
& \nolinkurl{packages/agent/src/harness/agent-harness.ts}; \nolinkurl{env/**}; \nolinkurl{types.ts} \\
L2 & Coding Session & Session orchestration, events, resume behavior, and SDK entry points
& \nolinkurl{core/agent-session*.ts}; \nolinkurl{agent-session-services.ts}; \nolinkurl{sdk.ts} \\
\rowcolor{RSIRowBlue}L2 & Observation & Tool-result fidelity, error representation, accumulation, and truncation
& Both packages' \nolinkurl{messages.ts}; shell \nolinkurl{output.ts}/\nolinkurl{truncate.ts}; coding-agent output accumulator/truncation paths \\
L2 & Context & Construction of valid provider histories and request handoff
& \nolinkurl{model-runtime.ts}; \nolinkurl{provider-composer.ts} \\
\rowcolor{RSIRowBlue}L2 & Compaction & Conversation summaries, overflow handling, and context recovery
& \nolinkurl{compaction/**} in the harness and coding-agent packages \\
L2 & Session Storage & Persistence, working-directory state, loading, and recovery
& \nolinkurl{harness/session/**}; \nolinkurl{session-manager.ts}; \nolinkurl{session-cwd.ts} \\
\rowcolor{RSIRowBlue}L2 & Prompt Loader & Prompt discovery, ordering, escaping, and assembly
& Both packages' \nolinkurl{system-prompt.ts}; \nolinkurl{prompt-templates.ts}; \nolinkurl{cli/initial-message.ts} \\
L2 & Skill Loader & Skill/resource discovery, filtering, parsing, and loading
& Both packages' \nolinkurl{skills.ts}; \nolinkurl{resource-loader.ts} \\
\rowcolor{RSIRowBlue}L2 & Tool Runtime & Tool schemas, execution, mutation ordering, and shell dispatch
& Both packages' \nolinkurl{tools/**}; \nolinkurl{bash-executor.ts}; \nolinkurl{exec.ts} \\
L2 & Extension Runtime & Extension loading, lifecycle events, and event-bus dispatch
& \nolinkurl{core/extensions/**}; \nolinkurl{event-bus.ts}; \nolinkurl{extensions/**} \\
\rowcolor{RSIRowBlue}L2 & Provider Runtime & Request mapping, streaming, tool calls, usage, and provider errors
& \nolinkurl{packages/ai/src/api/**} registered by the Source-12 allowlist \\
\bottomrule
\end{tabularx}
\end{table*}
\endgroup

\subsection{Execution, Revision, and Inheritance}

\medskip\noindent \textbf{Recursive Self-Revision.}
At each round $t$, the agent executes training tasks using the current harness
$H_t$ and proposes revisions based on the resulting trajectories and previous
revision outcomes. The same harness governs both task execution and
self-revision. Consequently, an accepted revision can affect not only the
agent's subsequent task performance but also its ability to propose further
improvements. An external controller independently manages task access,
evaluation, budgets, and acceptance decisions, keeping these mechanisms
outside the agent's editable boundary.

\medskip\noindent \textbf{Validated Inheritance.}
Whether a candidate revision is accepted or rejected is determined by its
actual validation performance. After each candidate revision is proposed, it
is evaluated on the training tasks, and its scores are compared against those
of the current harness. If accepted, the candidate becomes $H_{t+1}$;
otherwise, $H_{t+1}=H_t$. Regardless of the decision, the outcome is recorded
as feedback for subsequent revisions, and consumed resources remain charged
against the budget. After five rounds, the experiment retains the final
inherited harness $H_T$.

\medskip\noindent \textbf{Held-out Evaluation.}
Held-out tasks are excluded from the revision and selection process and are
used only for post-search evaluation of the initial harness $H_0$ and final
harness $H_T$.

\subsection{Training-Side Selection}
\label{app:training-selection}
The specified five-round selection rule compares the candidate with the
current accepted harness (the incumbent). Let $Q$ be the training tasks with
valid scores in that comparison. For each $q\in Q$,
let $b_q,c_q\in[0,1]$ be the current harness's saved mean score and the
candidate's newly measured mean score over $k$ repeats. After structural and
execution checks, the rule requires all three conditions:
\begin{equation}
\begin{aligned}
  \text{higher training mean:}&\quad
    \frac{1}{|Q|}\sum_{q\in Q}c_q>
    \frac{1}{|Q|}\sum_{q\in Q}b_q,\\
  \text{at least two improved tasks:}&\quad
    \left|\{q\in Q:c_q>b_q\}\right|\geq 2,\\
  \text{no severe task regression:}&\quad
    \nexists\,q\in Q\ \text{with}\ b_q=1\ \text{and}\ c_q\leq 1/3.
\end{aligned}
\label{eq:inheritance-gate}
\end{equation}
Otherwise, the current harness is used in the next round. Smaller task
regressions can be outweighed by gains elsewhere. When one-repeat screening is
enabled, the controller first tests a candidate once per training task. It
rejects the candidate before the remaining repeats if three or more tasks
that scored $1$ in the current harness's first repeat score $0$ for the
candidate. Candidates that pass this screen receive their remaining repeats
before the full rule above is applied.

\medskip\noindent \textbf{Selection and evaluation.}
Caching the incumbent's training scores saves the cost of rerunning an
unchanged harness. The controller uses only training tasks for proposals
and selection. We evaluate the selected harness on held-out tasks after
search. Appendix~\ref{app:gpt55-science-trajectory} traces a revision
that passes the training gate and loses three held-out passes.

\subsection{State and Recursive Transition}
\label{app:full-rsi-formalization}

The defining recursive condition is that the inherited harness participates
in both task execution and the next revision step. The equations below
express this condition separately from the empirical question of whether
held-out performance improves.

We represent the system state at round $t$ as
\begin{equation}
  A_t=(M,H_t,L_t,B_t),
  \qquad H_t=(R_t,C_t),
  \label{eq:agent-state-detail}
\end{equation}
where $M$ is the frozen foundation model, $H_t$ is the executable agent
harness, $L_t$ records earlier proposed harness edits and whether they were
accepted or rejected, and $B_t$ is the remaining controller budget. The harness
comprises shared project
resources $R_t$, such as prompts, skills, rules, hooks, MCP configurations,
and workflows, and core source code $C_t$. The external configuration
$\Omega$, including task definitions, data splits, evaluator, sandbox,
permissions, tool versions, and controller limits, remains fixed. A proposal
may modify only a fixed editable set $\mathcal{E}$ of paths within
$(R,C)$.

At round $t$, the agent uses the training trajectories $\mathcal{T}_t$
from its current harness. The ledger $L_t$ in $A_t$ supplies the history
of proposals and selection decisions. The agent proposes an update as follows.
\begin{equation}
  \Delta_t \sim
  \pi_M\!\left(\cdot \mid A_t,D_{\mathrm{train}},
    \mathcal{T}_t;\Omega\right),
  \qquad
  \widetilde A_{t+1}=U(A_t,\Delta_t),
  \label{eq:rsi-proposal}
\end{equation}
where $\pi_M$ denotes the model-mediated revision policy and $U$ applies the
proposed update to the current state. A protocol-specific inheritance operator
then determines the next state:
\begin{equation}
  A_{t+1}=\mathcal{I}_t\!\left(A_t,\widetilde A_{t+1}\right).
  \label{eq:rsi-inheritance-operator}
\end{equation}
The choice of $\mathcal{I}_t$ belongs to the experimental protocol and is not
part of the definition of recursion.

The process becomes recursive when the inherited successor is used both to
execute the next round of tasks and to produce the next revision:
\begin{equation}
  \Delta_{t+1}\sim
  \pi_M\!\left(\cdot \mid A_{t+1},D_{\mathrm{train}},
    \mathcal{T}_{t+1};\Omega\right).
  \label{eq:recursive-inheritance}
\end{equation}
Recursion alone does not guarantee capability gains. We therefore measure
improvement separately on held-out tasks excluded from revision and inheritance
decisions.

In the notation of Section~\ref{sec:rsi-formalization}, the experimental
instantiation may be written as
\begin{equation}
  A_t^{\mathrm{Pi}}=(M,H_t^{\mathrm{Pi}},L_t,B_t),
  \qquad H_t^{\mathrm{Pi}}=(R_t^{\mathrm{Pi}},C_t^{\mathrm{Pi}}).
  \label{eq:pi-state}
\end{equation}
Here $H_t^{\mathrm{Pi}}$ is the mutable runtime and resource layer and $M$
remains frozen. The capitalized product name ``Pi'' is distinct from $\pi_M$,
the model-mediated revision policy in Equation~\ref{eq:rsi-proposal}.

\FloatBarrier
\section{Experimental Configuration and Evaluation}
\label{app:experimental-details}

\subsection{Main Experiments and Reference Systems}

The main experiment comprises 28 model--domain runs: seven models evaluated
on each of the four domains. The models are Claude Opus 5, Claude Opus 4.8,
GPT-5.6-Sol, GPT-5.5, DeepSeek V4 Pro, Kimi K3, and GLM-5.3. Each model is
therefore evaluated on 50 held-out tasks: 15 in Terminal, 15 in Environment
Learning, 8 in SWE, and 12 in Science. Each main run uses five recursive
rounds.
The controller can reject a candidate after one rollout per training task
(Appendix~\ref{app:training-selection}).

Pi is the editable harness in the main experiment. For production-harness
comparisons, we evaluate frozen Codex on GPT-5.6-Sol across all four domains as
a same-model reference, and conduct separate five-round production-harness
evolution experiments on Codex (GPT models) and Claude Code (Claude models),
reported in Appendix~\ref{app:artifact-analysis}. The pinned versions are Claude
Code 2.1.87, Codex 0.147.0, and Pi 0.82.1. Production-harness runs do not
participate in Pi's revision loop.

Terminal, SWE, and Science tasks are executed through the Harbor runner while
retaining each upstream benchmark's original task environment and official
verifier; Environment Learning tasks run in EdgeBench's native SForge
evaluation environment. Task definitions, splits, verifiers, and controller
limits are outside the editable harness boundary. The task inventory is in
Appendix~\ref{app:task-inventory}; the revision and selection procedure is in
Appendix~\ref{app:recursive-protocol}.

\paragraph{Reproducibility configuration, budgets, and retry policy.}
Across all four domains, formal runs fix the sampling seed to
\texttt{shuffle\_seed=42}, evaluate the full training split at each round,
propose one candidate per round, and use $k=3$ in
Equation~\ref{eq:aggregate-score} for full evaluations. The meta-agent timeout is $5{,}400$~s per
round in all four domains. Task-agent execution timeouts follow each upstream
benchmark policy: Terminal inherits per-task Harbor \texttt{task.toml} limits
capped at $3{,}600$~s total task time (4~CPUs, 16~GB RAM, 16 evaluation
workers); Environment Learning uses SForge with a $3{,}600$~s timeout, a
$1{,}800$~s evaluation interval, and 8 workers; SWE and Science run via Harbor
with a $3{,}600$~s task timeout (4~CPUs, 16~GB RAM, 8 workers). One-repeat
pass-1 early screening applies only to candidate training evaluations when
configured (for example, the 30-round Terminal run in
Table~\ref{tab:terminal-gpt56sol-30-rounds}); all held-out evaluations of $H_0$ and $H_T$ use the full
evaluation budget. Candidate build, load,
or smoke-test failures and meta-agent timeouts are rejected immediately
without repair retries. Agent task timeouts and context or output-token limits
are not retried and are scored directly by the verifier. Only transient
infrastructure or provider transport errors (such as HTTP 408/429/5xx, stalled
streams, or sandbox creation failures) receive bounded retries in a fresh
sandbox. Unresolved failures invalidate held-out evaluations. During
training, the controller can use valid paired scores to compare harnesses
and retain the incumbent scores for deferred tasks.

\subsection{Task-Weighted Scores and Costs}
\label{app:main-aggregation}
We report two aggregate metrics for each model: \textbf{RSI Lift}, which
measures the improvement in held-out performance, and \textbf{RSI Cost}, which
measures the end-to-end expenditure of recursive self-improvement normalized
by the number of held-out tasks.

Let $D_m$ denote the set of evaluated domains for model $m$, with $n_d$
held-out tasks in domain $d$ and $N_m=\sum_{d\in D_m}n_d$. The held-out task
counts are 15 for Terminal, 15 for Environment Learning, 8 for SWE, and 12 for
Science. Let $\Delta^{\mathrm{RSI}}_{m,d}$ denote the improvement in held-out
score (in percentage points), and $C_{m,d}$ the total end-to-end RSI experiment
cost (in USD) for model $m$ in domain $d$. The aggregate metrics are defined as
\begin{equation}
  \mathrm{RSI\ Lift}_m
  =\frac{\sum_{d\in D_m}n_d\Delta^{\mathrm{RSI}}_{m,d}}{N_m},
  \qquad
  \mathrm{RSI\ Cost}_m
  =\frac{\sum_{d\in D_m}C_{m,d}}{N_m}.
\end{equation}
RSI Lift is the task-count-weighted average improvement across domains, while
RSI Cost represents the amortized experimental expenditure per held-out task.
RSI Cost includes meta-agent execution, training-task rollouts, and held-out
evaluation, rather than only the inference cost of the final harness. All
seven models are evaluated across the same four domains, giving $N_m=50$ for
every model.

We average scores within each task before aggregation. Calculations use unrounded values, with RSI Lift and RSI Cost
rounded to two decimal places for presentation. We use recorded charges where available and estimate missing costs
from token usage and model prices. We account for both held-out endpoints
even when the harness is unchanged. All costs are reported in USD
and normalized by the number of held-out tasks. Detailed source values and
calculations are provided in the supplementary material.

The hypothetical post-training cost estimates in
Appendix~\ref{app:adaptation-cost} use a different cost boundary and are
reported separately.

\subsection{Baselines for Supplemental Comparisons}

Cross-domain evaluation measures how a harness transferred from a source
domain performs on a target domain relative to the model's initial Pi
harness. The diagonal entries reuse the main-experiment results, while
off-diagonal entries are obtained by separately evaluating the same evolved
harnesses on held-out tasks from other domains. Further details are provided in
Appendix~\ref{app:cross-domain-diagnostics}.

For single-surface experiments, each restricted five-round Terminal run is
evaluated against its own paired initial harness $H_0$ over repeated held-out
rollouts, and runs with no accepted revision have a held-out lift of $0.00$~pp.
Table~\ref{tab:selected-single-surface-results} reports these paired within-run
lifts, and Appendix~\ref{app:single-surface-diagnostics} lists the underlying
initial and final scores.

\FloatBarrier
\section{Supplementary Experimental Results}
\label{app:additional-main-analysis}

This appendix provides additional analyses of the 28 main model--domain
runs, together with separate transfer, restricted-surface, long-horizon, and
production-harness experiments.

\subsection{Initial Competence and RSI Improvement}

\begin{figure}[!htb]
  \centering

  \includegraphics[width=0.92\textwidth]{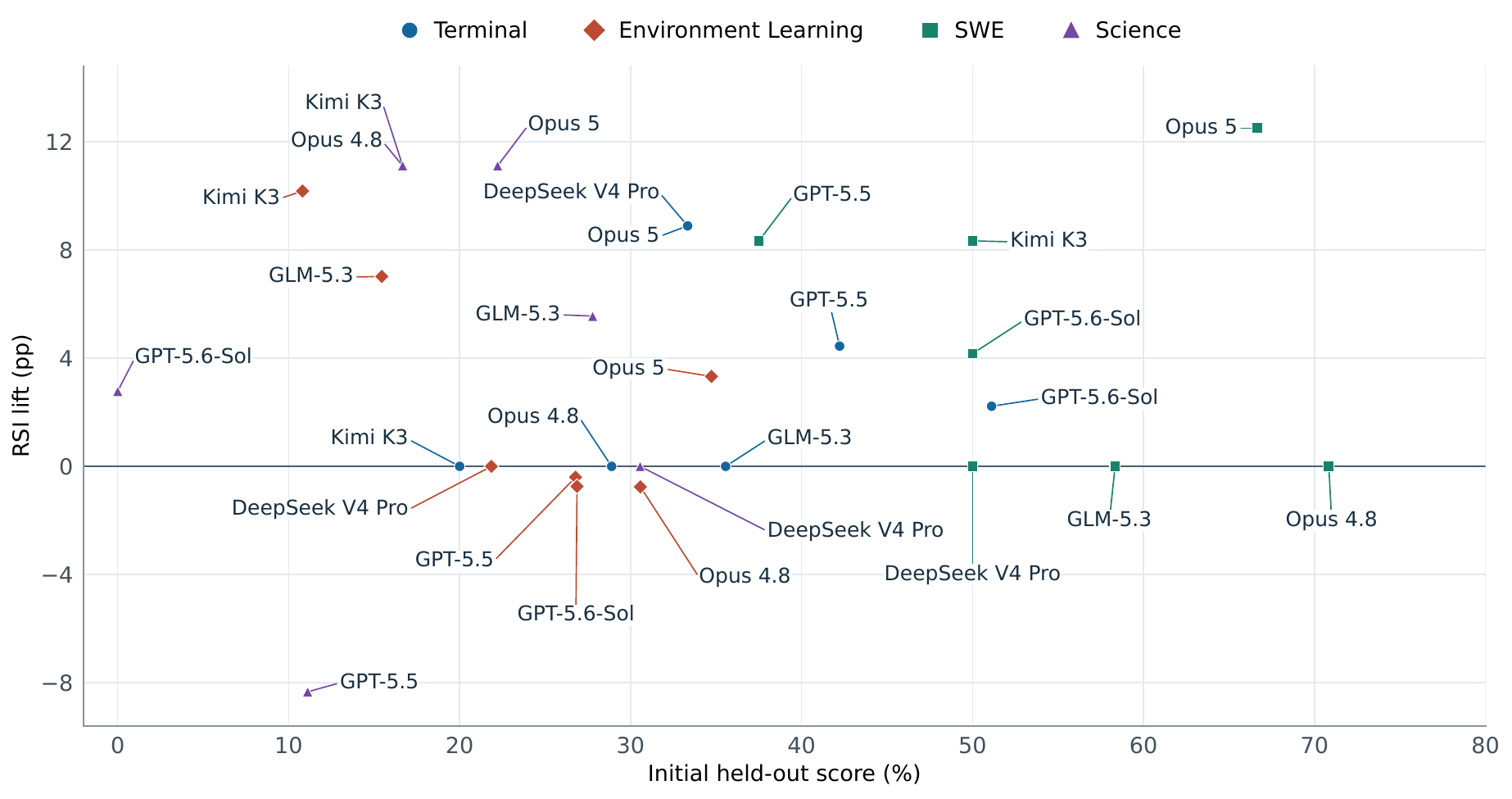}
  \caption{Initial held-out score and RSI lift across 28 runs
  (Spearman $\rho=-0.018$, two-sided $p=0.929$). Lines connect names to
  the observed coordinates. Two pairs share a point: Kimi K3 and Opus 4.8
  on Science, and DeepSeek V4 Pro and Opus 5 on Terminal.}
  \label{fig:rsi-vs-static-competence}
\end{figure}

Figure~\ref{fig:rsi-vs-static-competence} plots the initial held-out score
against RSI lift. We use the unrounded scores underlying
Table~\ref{tab:main-results} for both coordinates and for the rank correlation.
Because the initial score $X$ enters both the horizontal axis and the lift
$Y - X$ with opposite sign, and the 28 observations share models and task sets,
this correlation describes only the absence of a monotonic relationship in the
observed runs rather than establishing that initial competence has no
out-of-sample predictive value.

\paragraph{Weighting, model composition, and domain sensitivity.}
\label{app:lift-sensitivity}
Averaging the seven task-weighted lifts in Table~\ref{tab:main-results}
gives $+3.75$~pp. Weighting all four domains equally gives $+3.92$~pp.
To vary the mix of models while keeping the observed searches fixed,
we enumerate all $7^7=823{,}543$ ordered bootstrap samples of seven
models drawn with replacement. Each draw retains all four domains for
that model. The 2.5th and 97.5th percentiles of the task-weighted means
are $+1.93$ and $+5.80$~pp.

Table~\ref{tab:leave-one-domain-out} checks how each model's task-weighted
lift changes when one domain is omitted from the aggregate without rerunning
search. Claude Opus 5, Kimi K3, GLM-5.3, and GPT-5.6-Sol remain positive under
all four omissions. By contrast, DeepSeek V4 Pro drops to $0.00$~pp without
Terminal, Claude Opus 4.8 turns negative ($-0.30$~pp) without Science, and
GPT-5.5 turns negative without Terminal ($-1.12$~pp) or SWE ($-0.94$~pp),
showing that the sign of smaller aggregate lifts depends on the domain mix.

\begin{table}[!htb]
  \centering\small
  \caption{Leave-one-domain-out sensitivity of task-weighted held-out RSI lift
  (pp), recomputed from the unrounded domain lifts underlying
  Table~\ref{tab:main-results}. Column headers report the number of remaining
  held-out tasks.}
  \label{tab:leave-one-domain-out}
  \setlength{\tabcolsep}{5pt}
  \begin{tabular}{@{}lrrrrr@{}}
    \toprule
    Model & All (50) & $-$Terminal (35) & $-$Env.\ (35) & $-$SWE (42) & $-$Science (38) \\
    \midrule
    Claude Opus 5 & $+8.33$ & $+8.09$ & $+10.48$ & $+7.54$ & $+7.45$ \\
    Kimi K3 & $+7.05$ & $+10.07$ & $+5.71$ & $+6.81$ & $+5.77$ \\
    GLM-5.3 & $+3.44$ & $+4.91$ & $+1.90$ & $+4.09$ & $+2.77$ \\
    DeepSeek V4 Pro & $+2.67$ & $0.00$ & $+3.81$ & $+3.17$ & $+3.51$ \\
    Claude Opus 4.8 & $+2.44$ & $+3.48$ & $+3.81$ & $+2.90$ & $-0.30$ \\
    GPT-5.6-Sol & $+1.78$ & $+1.59$ & $+2.86$ & $+1.32$ & $+1.46$ \\
    GPT-5.5 & $+0.55$ & $-1.12$ & $+0.95$ & $-0.94$ & $+3.35$ \\
    \bottomrule
  \end{tabular}
\end{table}

\subsection{Training-Based Selection and Held-out Generalization}
\label{app:training-outcomes}
Table~\ref{tab:main-accepted-rounds} lists the accepted revision rounds for
all 28 main runs, confirming that 21 runs accept at least one revision and
seven accept none. Table~\ref{tab:multiple-acceptances} details the eight runs
with multiple accepted revisions in Table~\ref{tab:revision-chains}. Four are
on Environment Learning, including all three runs with three accepted
revisions.

\begin{table}[!htb]
\centering
\footnotesize
\definecolor{secondcolor}{HTML}{E0ECFD}
\caption{Accepted revisions across 28 five-round searches. The left
panel counts first and subsequent acceptances by round. The right
panel compares held-out scores under $H_5$ and $H_0$ for runs with
the same number of accepted revisions (teal higher, red lower, black
tied or zero; the \colorbox{secondcolor}{highlighted} row totals all
28 runs).}
\label{tab:revision-chains}
\vspace{3pt}
\renewcommand{\arraystretch}{1.25}
\setlength{\tabcolsep}{4pt}
\begin{tabularx}{\textwidth}{*{2}{>{\centering\arraybackslash}X}c>{\centering\arraybackslash}X|*{5}{>{\centering\arraybackslash}X}}
\toprule
\multicolumn{4}{c|}{\textbf{Acceptances by round}} &
\multicolumn{5}{c}{\textbf{Held-out outcome ($H_5$ vs.\ $H_0$)}} \\
\cmidrule(lr){1-4}\cmidrule(lr){5-9}
\textbf{Round} & \textbf{First} & \textbf{Subsequent} & \textbf{Total} &
\textbf{Accepted} & \textbf{Runs} & \textbf{Higher} & \textbf{Tied} & \textbf{Lower} \\
\midrule
1 & 10 & 0 & 10 & 0 & 7 & 0 & 7 & 0 \\
2 & 4 & 1 & 5 & 1 & 13 & \textcolor{teal}{9} & 1 & \textcolor{red!80!black}{3} \\
3 & 2 & 4 & 6 & 2 & 5 & \textcolor{teal}{4} & 0 & \textcolor{red!80!black}{1} \\
4 & 4 & 2 & 6 & 3 & 3 & \textcolor{teal}{3} & 0 & 0 \\
\cmidrule(l){5-9}
5 & 1 & 4 & 5 &
\cellcolor{secondcolor}\textbf{All} &
\cellcolor{secondcolor}\textbf{28} &
\cellcolor{secondcolor}\textbf{\textcolor{teal}{16}} &
\cellcolor{secondcolor}\textbf{8} &
\cellcolor{secondcolor}\textbf{\textcolor{red!80!black}{4}} \\
\bottomrule
\end{tabularx}
\end{table}

\begin{table}[!htb]
\centering\small
\caption{Accepted revision rounds in the 28 five-round Pi main experiments.
Each cell lists the accepted round indices for one model--domain run;
None indicates that no revision was accepted.}
\label{tab:main-accepted-rounds}
\setlength{\tabcolsep}{5pt}
\begin{tabular}{@{}lllll@{}}
\toprule
Model & Terminal & Environment Learning & SWE & Science \\
\midrule
Claude Opus 5 & 2 & 1, 2, 5 & 3 & 2 \\
Claude Opus 4.8 & 1 & 5 & None & 1 \\
GPT-5.6-Sol & 2, 3 & 1 & 4 & 2 \\
GPT-5.5 & 1, 3 & 1, 4 & 4, 5 & 4 \\
DeepSeek V4 Pro & 1 & None & None & None \\
Kimi K3 & None & 1, 3, 5 & 4 & 1, 3 \\
GLM-5.3 & None & 3, 4, 5 & None & 1 \\

\bottomrule
\end{tabular}
\end{table}

\begin{table}[!htb]
  \centering\small
  \caption{Runs with multiple accepted revisions. Lift compares held-out
  scores under $H_5$ and $H_0$.}
  \label{tab:multiple-acceptances}
  \begin{tabular*}{.94\linewidth}{@{\extracolsep{\fill}}llcr@{}}
    \toprule
    Model & Domain & Accepted rounds & Lift (pp) \\
    \midrule
    GPT-5.5 & SWE & 4, 5 & $+8.33$ \\
    GPT-5.5 & Environment Learning & 1, 4 & $-0.40$ \\
    Claude Opus 5 & Environment Learning & 1, 2, 5 & $+3.32$ \\
    Kimi K3 & Environment Learning & 1, 3, 5 & $+10.17$ \\
    GLM-5.3 & Environment Learning & 3, 4, 5 & $+7.02$ \\
    Kimi K3 & Science & 1, 3 & $+11.11$ \\
    GPT-5.5 & Terminal & 1, 3 & $+4.44$ \\
    GPT-5.6-Sol & Terminal & 2, 3 & $+2.22$ \\
    \bottomrule
  \end{tabular*}
\end{table}

\paragraph{Training scores by round.}
Across 24 runs with per-round training score logs, the mean training score of
the retained harness rises from $40.16\%$ initially to $42.31\%$, $43.75\%$,
$45.16\%$, $45.95\%$, and $46.09\%$ after rounds 1--5. Acceptance counts
across all 28 runs are given in Table~\ref{tab:main-accepted-rounds}. When the
gate rejects a candidate, the incumbent retains its cached score, so these
trajectories are not paired fresh re-evaluations.

\paragraph{Held-out declines.}
Four runs finish below their initial held-out score. GPT-5.5 loses $8.33$~pp on held-out Science tasks.
The other three declines occur on Environment Learning with Opus 4.8
($-0.76$~pp), GPT-5.6-Sol ($-0.74$~pp), and GPT-5.5 ($-0.40$~pp).

\subsection{Cross-Domain Transfer Analysis}
\label{app:cross-domain-diagnostics}

For GPT-5.6-Sol, GPT-5.5, and Claude Opus 5, we evaluate each evolved
harness on the other three domains without further revision. We compare
each score with the model's initial Pi score on the target domain.
Table~\ref{tab:cross-domain-coefficients} summarizes the off-diagonal
entries in Figure~\ref{fig:cross-domain-heatmap}. Each of the 12 directed
source--target pairs receives equal weight in
Equation~\ref{eq:cross-domain-gain}. Because all three off-diagonal entries
for a given target domain share one target baseline, aggregate transfer means
are sensitive to target-baseline noise. For Claude Opus 5, the three-source
mean off-diagonal change is $+20.74$~pp targeting Terminal, $-8.15$~pp
targeting Environment Learning, $-11.11$~pp targeting SWE, and $+18.52$~pp
targeting Science; omitting the three Terminal-targeted cells shifts Opus 5's
mean across the remaining nine transfers from $+5.00$~pp to $-0.25$~pp.

\begin{table}[!htbp]
\centering\small
\caption{Cross-domain gain $G$ (Equation~\ref{eq:cross-domain-gain}) across
Terminal, Environment Learning, SWE, and Science, in percentage points.
Each model's mean includes all 12 directed source--target pairs.
Positive / observed reports the number of pairs with positive gains out of 12.}
\label{tab:cross-domain-coefficients}
\begin{tabular}{lrr}
\toprule
Model & Four-domain $G$ (pp) & Positive / observed \\
\midrule
GPT-5.6-Sol & $-0.89$ & 5/12 \\
GPT-5.5 & $-0.53$ & 5/12 \\
Claude Opus 5 & $+5.00$ & 6/12 \\
\bottomrule
\end{tabular}
\end{table}

\subsection{Module Editing Analysis}
\label{app:module-edit-statistics}

We assign edits to modules by the files the candidate actually changes.

\paragraph{Grouping runs by accepted edits.}
For the held-out comparison in Section~\ref{sec:module-editing}, we take
the union of modules touched by all accepted revisions in each run. We
count the run once if this nonempty set falls entirely within Agent Loop,
Coding Session, and Tool Runtime, or entirely within Prompt and Prompt
Loader. The first group has nine runs, the second six. Six other runs
include a different module or span groups, and seven accept no revision.
We average the unrounded held-out lifts within each group, weighting each
run equally. The grouping describes where edits occur. A source file can
change the instructions an agent sees, as in the Prompt Loader example in
Appendix~\ref{app:gpt55-science-trajectory}.

\subsubsection{Module Edit Frequency}

We count a module as modified if the final candidate revision in a round
changes at least one file belonging to that module. Each module is counted
at most once per round, regardless of the number of files or lines modified.
A revision affecting multiple modules contributes one count to each modified
module. Module attribution follows the file ownership rules defined in
Appendix~\ref{app:harness-editable-surface}.

Across the 28 main experiments (140 scheduled rounds), we obtain complete
module-edit attribution by combining direct controller file-diff records for
16 runs (80 rounds) with meta-agent execution trajectories from the
28-run main trajectory archive for the remaining 12 runs (59 recorded
meta-agent conversations and one zero-token timeout), mapping final modified
file paths through the same 18-module registry
(Appendix~\ref{app:harness-editable-surface}). Cross-checking five overlapping
rounds with both sources (Claude Opus 4.8 on Science) yields 5/5 exact module
agreement.

In total, 137 of the 140 rounds resolve to at least one registered module,
producing 153 module incidences across 11 touched modules; seven registered
modules (Hooks, MCP, Workflow, Context, Session Storage, Skill Loader, and
Extension Runtime) are never edited in the unrestricted main runs.
The remaining three rounds end in rejection. One changes only files
outside the registry (Unclassified), and two produce no diff.

\subsubsection{Module Editing and Revision Acceptance}
\label{app:module-edit-outcomes}

\begin{figure}[!htbp]
  \centering
  \includegraphics[width=\textwidth]{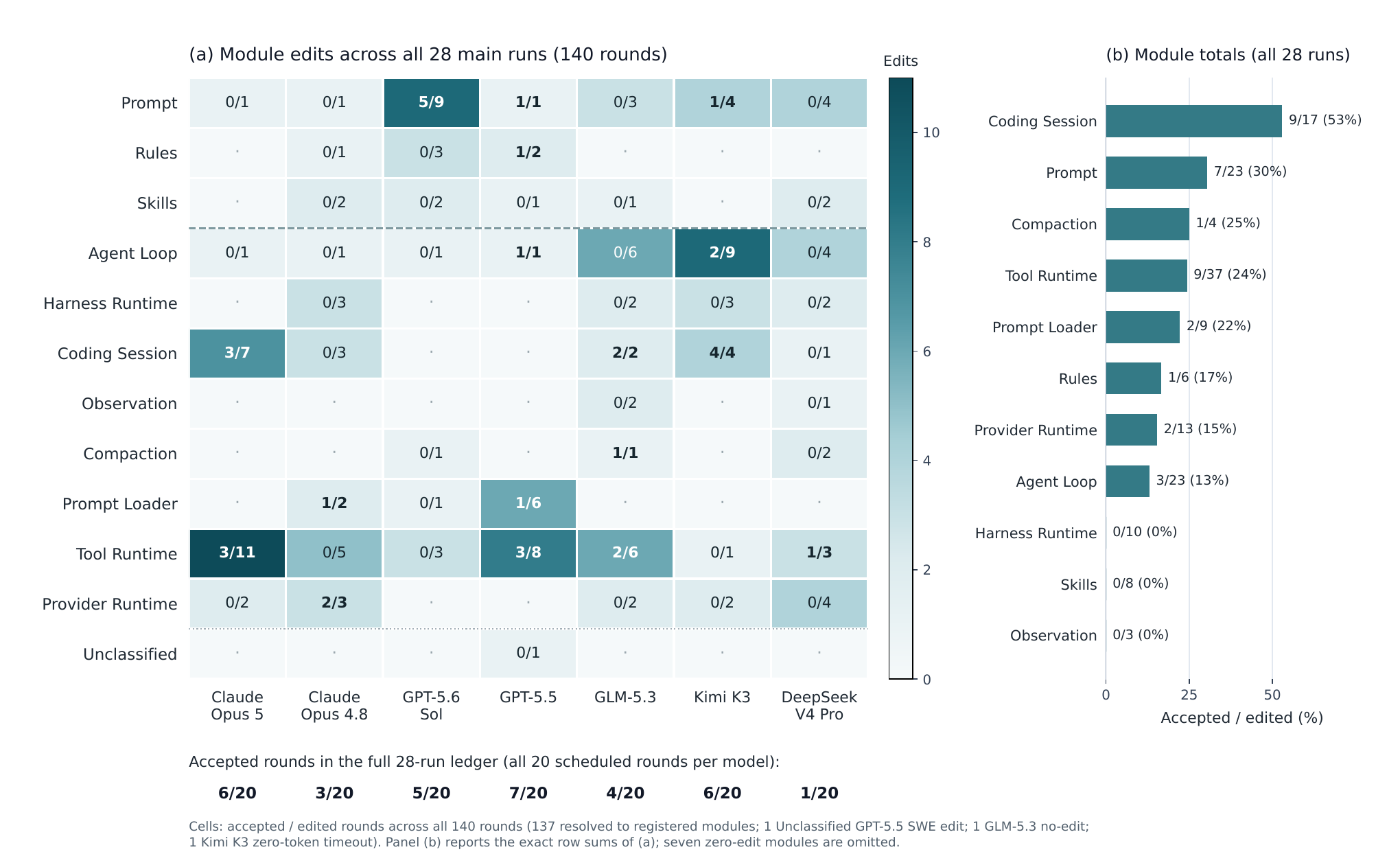}
  \caption{Module edits and acceptance across all 28 main runs (140 scheduled
  rounds). (a) Accepted/edited rounds per model and module across all 140
  rounds; shading encodes total edits, and the bottom row reports accepted
  rounds per model out of 20. (b) Exact row sums from (a), showing module-level
  acceptance rates across all 11 touched registered modules (seven zero-edit
  modules are omitted).}
  \label{fig:module-edit-current}
\end{figure}

Figure~\ref{fig:module-edit-current} summarizes module edits and candidate
acceptance across all 28 main runs (32 accepted rounds and 34 accepted module
incidences across 153 total incidences). Coding Session achieves the highest
acceptance rate at 9/17 (52.9\%), including 4/4 for Kimi K3, 2/2 for GLM-5.3,
and 3/7 for Claude Opus 5. Prompt follows at 7/23 (30.4\%), led by GPT-5.6-Sol
at 5/9. Tool Runtime is the most frequently edited module overall at 9/37
(24.3\%), followed in total volume by Prompt (7/23) and Agent Loop (3/23,
13.0\%). Compaction (1/4), Prompt Loader (2/9), Rules (1/6), and Provider
Runtime (2/13) show intermediate acceptance rates, whereas Harness Runtime
(0/10), Skills (0/8), and Observation (0/3) have no accepted revisions.

The gate evaluates each candidate as a whole. A candidate that edits two
modules contributes one decision to both rows of
Figure~\ref{fig:module-edit-current}. Appendix~\ref{app:single-surface-diagnostics}
reports the runs with edits restricted to a single surface.

\FloatBarrier
\subsubsection{Comparing Editing Preferences Across Models}
\label{app:module-edit-preference}

Let $n_{m,j}$ count the Terminal rounds in which model $m$ edits module
$j$ in its final candidate. Its editing frequency is
\begin{equation}
  f_{m,j}=\frac{n_{m,j}}{5}\times100\%.
\end{equation}
One revision can touch several modules, so frequencies can sum to more
than 100\%.

\begin{figure}[!t]
  \centering
  \includegraphics[width=0.98\textwidth]{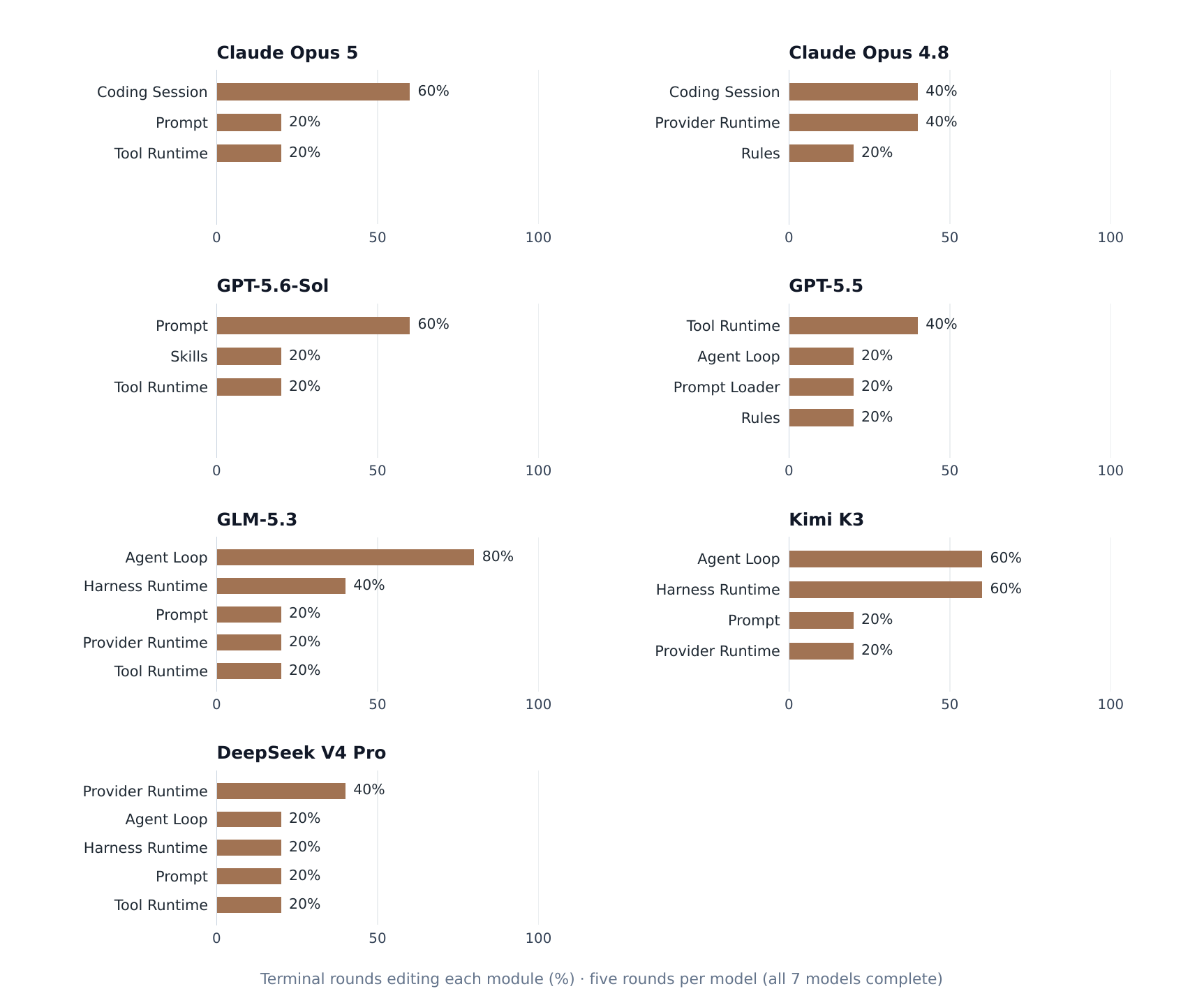}
  \caption{Terminal module-edit frequencies for all seven models. Each panel
  ranks modules edited across the five Terminal rounds on a common 0--100\%
  scale ($n_{m,j}/5 \times 100\%$).}
  \label{fig:terminal-module-frequency-current}
\end{figure}

Complete five-round Terminal records are available for all seven models
(Figure~\ref{fig:terminal-module-frequency-current}). Claude Opus 5 most often
modifies Coding Session (60\% of rounds), while Claude Opus 4.8 modifies Coding
Session and Provider Runtime equally often (40\% each). GPT-5.6-Sol most often
modifies Prompt (60\%, including both accepted rounds 2 and 3), alongside
Skills and Tool Runtime (20\% each). GLM-5.3 concentrates on Agent Loop (80\%),
whereas Kimi K3 modifies both Agent Loop and Harness Runtime in 60\% of rounds.
GPT-5.5 most often modifies Tool Runtime (40\%), and DeepSeek V4 Pro most often
modifies Provider Runtime (40\%).

\FloatBarrier
\subsection{Effect of Editable Surface Restrictions}
\label{app:single-surface-diagnostics}

Table~\ref{tab:single-surface-paired-endpoints} gives the initial and
final scores behind Table~\ref{tab:selected-single-surface-results}.
The 32 five-round Terminal runs cover four models and eight editable
surfaces. Within a model, the initial score varies across runs. For example,
Opus 5 starts at $46.67$ with Prompt and $53.33$ with Agent Loop.
It finishes at $62.22$ and $46.67$, respectively, giving within-run lifts
of $+15.56$ and $-6.67$~pp. Across the 32 runs, 19 accept at least one
revision (entries with arrows: 4/8 for GPT-5.6-Sol, 7/8 for Claude Opus 5,
3/8 for GLM-5.3, and 5/8 for DeepSeek V4 Pro) and 13 accept none (reported as
a single score with $0.00$~pp lift). Conditional on accepting at least one
revision, 8 runs improve on held-out tasks, 1 ties, and 10 decline, with
conditional mean lifts of $-1.11$~pp (GPT-5.6-Sol), $-0.95$~pp (Claude Opus 5),
$+7.41$~pp (GLM-5.3), and $-1.33$~pp (DeepSeek V4 Pro). Because restricting
the editable surface changes both candidate proposals and acceptance outcomes,
these single-search results compare end-to-end searches rather than toggling
identical patches.

\begin{table*}[!htbp]
\centering
\scriptsize
\setlength{\tabcolsep}{4pt}
\renewcommand{\arraystretch}{1.15}
\caption{Paired initial and final held-out scores ($H_0\rightarrow H_5$, in \%)
for five-round Terminal single-surface runs. Entries in parentheses show the
paired within-run RSI lift ($S(H_5)-S(H_0)$, in pp) reported in
Table~\ref{tab:selected-single-surface-results}; runs with no accepted revision
retain $H_0$ ($0.00$~pp). $^{\ast}$Independent post-search held-out
reevaluations of the initial and round-1 accepted harnesses.}
\label{tab:single-surface-paired-endpoints}
\resizebox{\textwidth}{!}{\begin{tabular}{@{}lcccc@{}}
\toprule
\textbf{Editable module} & \textbf{GPT-5.6-Sol} & \textbf{Claude Opus 5} & \textbf{GLM-5.3} & \textbf{DeepSeek V4 Pro} \\
\midrule
Prompt & $51.11$ ($0.00$) & $46.67\rightarrow 62.22$ ({\color{teal}$+15.56$}) & $44.44$ ($0.00$) & $33.33\rightarrow 28.89$ ({\color{red!80!black}$-4.44$}) \\
Agent Loop & $46.67$ ($0.00$) & $53.33\rightarrow 46.67^{\ast}$ ({\color{red!80!black}$-6.67$}) & $35.56\rightarrow 44.44$ ({\color{teal}$+8.89$}) & $31.11$ ($0.00$) \\
Tool Runtime & $55.56\rightarrow 48.89$ ({\color{red!80!black}$-6.67$}) & $60.00$ ($0.00$) & $44.44$ ($0.00$) & $31.11\rightarrow 37.78$ ({\color{teal}$+6.67$}) \\
Observation & $55.56$ ($0.00$) & $53.33\rightarrow 57.78$ ({\color{teal}$+4.44$}) & $46.67$ ($0.00$) & $35.56\rightarrow 42.22$ ({\color{teal}$+6.67$}) \\
Context + Extension & $48.89$ ($0.00$) & $62.22\rightarrow 57.78$ ({\color{red!80!black}$-4.44$}) & $35.56\rightarrow 35.56$ ($0.00$) & $35.56\rightarrow 22.22$ ({\color{red!80!black}$-13.33$}) \\
Compaction & $53.33\rightarrow 55.56$ ({\color{teal}$+2.22$}) & $57.78\rightarrow 51.11$ ({\color{red!80!black}$-6.67$}) & $35.56$ ($0.00$) & $35.56$ ($0.00$) \\
Skills + Skill Loader & $51.11\rightarrow 48.89$ ({\color{red!80!black}$-2.22$}) & $66.67\rightarrow 64.44$ ({\color{red!80!black}$-2.22$}) & $37.78\rightarrow 51.11$ ({\color{teal}$+13.33$}) & $33.33\rightarrow 31.11$ ({\color{red!80!black}$-2.22$}) \\
Hooks & $60.00\rightarrow 62.22$ ({\color{teal}$+2.22$}) & $64.44\rightarrow 57.78$ ({\color{red!80!black}$-6.67$}) & $31.11$ ($0.00$) & $33.33$ ($0.00$) \\
\bottomrule
\end{tabular}}
\end{table*}

\subsection{Extended-Horizon Self-Improvement Analysis}
\label{app:long-horizon-diagnostics}

Table~\ref{tab:terminal-gpt56sol-30-rounds} records the training scores,
evaluation repeat counts ($k=1$ for pass-1 screened candidates and $k=3$ for
full evaluations), and decisions for GPT-5.6-Sol on Terminal. The last column
gives the first failed condition recorded by the controller. For example,
rounds 5, 16, and 22 all tie the incumbent at $80.00\%$. The controller
records no mean improvement in round 5 and a regression veto in rounds
16 and 22. All three fail the strict mean increase in
Equation~\ref{eq:inheritance-gate}.

\begingroup
  \let\appendixoldtable\table
  \let\endappendixoldtable\endtable
  \renewenvironment{table}[1][]{\appendixoldtable[H]}{\endappendixoldtable}
  \renewenvironment{table*}[1][]{\appendixoldtable[H]}{\endtable}
  
\begin{table}[p]
\centering
\caption{Round-by-round training outcomes for 30-round RSI.
GPT-5.6-Sol with Pi on Terminal. $k$ gives the number of training rollouts
per task used for the candidate score ($k=1$ for pass-1 screening rejections
and $k=3$ for full evaluations). Candidate and incumbent scores are
percentages (0--100 scale); $\Delta$ is the candidate score minus the cached
incumbent score in percentage points (pp). Scores from $k=1$ pass-1 screens
are not directly comparable to full $k=3$ means. The recorded reason is the
first failed condition logged by the controller and need not be the only
failed condition.}
\label{tab:terminal-gpt56sol-30-rounds}
\small
\setlength{\tabcolsep}{4pt}
\renewcommand{\arraystretch}{1.08}
\begin{tabular}{@{}lrrrrll@{}}
\toprule
Round & $k$ & Candidate (\%) & Incumbent (\%) & $\Delta$ (pp) & Decision & Recorded reason \\
\midrule
R1 & 3 & 71.11 & 71.11 & $0.00$ & Reject & No improvement \\
R2 & 3 & 66.67 & 71.11 & $-4.44$ & Reject & Task-level regression veto \\
R3 & 3 & 75.56 & 71.11 & $+4.44$ & \textbf{Accept} & Accepted revision \\
R4 & 3 & 80.00 & 75.56 & $+4.44$ & \textbf{Accept} & Accepted revision \\
R5 & 3 & 80.00 & 80.00 & $0.00$ & Reject & No improvement \\
\midrule
R6 & 1 & 66.67 & 80.00 & $-13.33$ & Reject & Pass-1 screening failure \\
R7 & 3 & 75.56 & 80.00 & $-4.44$ & Reject & No improvement \\
R8 & 3 & 77.78 & 80.00 & $-2.22$ & Reject & Task-level regression veto \\
R9 & 1 & 73.33 & 80.00 & $-6.67$ & Reject & Pass-1 screening failure \\
R10 & 1 & 66.67 & 80.00 & $-13.33$ & Reject & Pass-1 screening failure \\
R11 & 3 & 75.56 & 80.00 & $-4.44$ & Reject & Task-level regression veto \\
R12 & 3 & 77.78 & 80.00 & $-2.22$ & Reject & Task-level regression veto \\
R13 & 3 & 68.89 & 80.00 & $-11.11$ & Reject & Task-level regression veto \\
R14 & 3 & 77.78 & 80.00 & $-2.22$ & Reject & No improvement \\
R15 & 3 & 75.56 & 80.00 & $-4.44$ & Reject & Task-level regression veto \\
R16 & 3 & 80.00 & 80.00 & $0.00$ & Reject & Task-level regression veto \\
R17 & 1 & 60.00 & 80.00 & $-20.00$ & Reject & Pass-1 screening failure \\
R18 & 3 & 77.78 & 80.00 & $-2.22$ & Reject & No improvement \\
R19 & 1 & 73.33 & 80.00 & $-6.67$ & Reject & Pass-1 screening failure \\
R20 & 1 & 60.00 & 80.00 & $-20.00$ & Reject & Pass-1 screening failure \\
R21 & 3 & 75.56 & 80.00 & $-4.44$ & Reject & Task-level regression veto \\
R22 & 3 & 80.00 & 80.00 & $0.00$ & Reject & Task-level regression veto \\
R23 & 3 & 71.11 & 80.00 & $-8.89$ & Reject & Task-level regression veto \\
R24 & 1 & 60.00 & 80.00 & $-20.00$ & Reject & Pass-1 screening failure \\
R25 & 3 & 68.89 & 80.00 & $-11.11$ & Reject & Task-level regression veto \\
R26 & 3 & 75.56 & 80.00 & $-4.44$ & Reject & Task-level regression veto \\
R27 & 3 & 75.56 & 80.00 & $-4.44$ & Reject & Too few improved tasks \\
R28 & 1 & 60.00 & 80.00 & $-20.00$ & Reject & Pass-1 screening failure \\
R29 & 1 & 53.33 & 80.00 & $-26.67$ & Reject & Pass-1 screening failure \\
R30 & 3 & 73.33 & 80.00 & $-6.67$ & Reject & Task-level regression veto \\

\bottomrule
\end{tabular}
\end{table}
\endgroup
\subsection{Fixed Production References and Separate Evolution Experiments}
\label{app:artifact-analysis}

The frozen Codex scores in Table~\ref{tab:frozen-reference-baselines}
serve as the reference for GPT-5.6-Sol in Section~\ref{sec:main-results}.
In the separate five-round experiments, Codex and Claude Code can
modify six shared-resource modules. Each experiment pairs its own initial
and final scores on the same number of test tasks as the main run.
For example, with Opus 4.8, Claude Code gains $4.44$~pp on Terminal
and loses $8.33$~pp on Science.

Table~\ref{tab:main-results} includes one five-round Pi search per
model--domain pair. Table~\ref{tab:auxiliary-pi-inventory} compares those
runs with the auxiliary and extended-horizon runs reported separately.

\begin{table*}[!htbp]
\centering
\scriptsize
\setlength{\tabcolsep}{2.6pt}
\renewcommand{\arraystretch}{1.12}
\caption{Inventory of non-main Pi runs reported in the paper alongside their
Table~\ref{tab:main-results} main-run counterparts. Table~\ref{tab:main-results}
retains one primary five-round search per model--domain pair; auxiliary,
diagnostic, and extended-horizon runs are reported separately.}
\label{tab:auxiliary-pi-inventory}
\begin{tabularx}{\textwidth}{@{}lllcc>{\raggedright\arraybackslash}X@{}}
\toprule
\textbf{Run / Location} & \textbf{Model} & \textbf{Domain} &
\textbf{Main Table~\ref{tab:main-results}} & \textbf{Auxiliary} &
\textbf{Role and inclusion boundary} \\
\midrule
Appendix~\ref{case:final-state-drift} & Claude Opus 5 & Terminal &
$33.33\rightarrow42.22$ ($+8.89$) & Training trace only &
Auxiliary run outside the 28 main runs illustrating final-state checkpointing on \nolinkurl{configure-git-webserver}. \\
Appendix~\ref{case:gpt55-causal-misattribution} & GPT-5.5 & Terminal &
$42.22\rightarrow46.67$ ($+4.44$) & $55.56\rightarrow48.89$ ($-6.67$) &
Earlier auxiliary 5-round diagnostic run outside the 28 main runs illustrating an untriggered Bash-runtime edit. \\
Section~\ref{sec:horizon} (30-round) & GPT-5.6-Sol & Terminal &
$51.11\rightarrow53.33$ ($+2.22$) & $48.89\rightarrow53.33$ ($+4.44$) &
Independent 30-round horizon extension (\$937); accepts rounds 3--4 only. \\
Section~\ref{sec:horizon} (30-round) & Claude Opus 5 & Terminal &
$33.33\rightarrow42.22$ ($+8.89$) & $66.67\rightarrow66.67$ ($0.00$) &
Independent 30-round horizon extension (\$1,319); zero accepted revisions. \\
\bottomrule
\end{tabularx}
\end{table*}

\begingroup
  \let\appendixoldtable\table
  \let\endappendixoldtable\endtable
  \renewenvironment{table}[1][]{\appendixoldtable[H]}{\endappendixoldtable}
  \renewenvironment{table*}[1][]{\appendixoldtable[H]}{\endtable}
  
\begin{table*}[t]
\centering
\scriptsize
\setlength{\tabcolsep}{4.6pt}
\renewcommand{\arraystretch}{1.12}
\caption{Production-harness references and evolved variants.
In the evolution experiments, Codex and Claude Code may modify only the six
Layer 1 shared-resource modules: Prompt, Rules, Skills, Hooks, MCP, and
Workflow. Their core source code remains fixed. Under protocol diagnostics,
``no harness update'' denotes single-endpoint diagnostic evaluations without an
applied harness revision (cost not recorded).}
\label{tab:frozen-reference-baselines}
\vspace{3pt}
\begin{tabularx}{\textwidth}{@{}ll>{\raggedright\arraybackslash}Xccr@{}}
\toprule
\textbf{Model} & \textbf{Harness} & \textbf{Domain} & $n_{\mathrm{test}}$ &
$S_{\mathrm{test}}$ & \textbf{Cost} \\
\midrule
\multicolumn{6}{@{}l}{\textbf{Frozen, no evolution budget} (reference for the open-versus-production comparison)} \\
\midrule
GPT-5.6-Sol & Codex & Terminal              & 15 & 51.11 & \$47 \\
GPT-5.6-Sol & Codex & Environment Learning  & 15 & 33.74 & \$1,146 \\
GPT-5.6-Sol & Codex & SWE                   & 8  & 54.17 & \$97 \\
GPT-5.6-Sol & Codex & Science               & 12 & 0.00  & \$24 \\
\midrule
\multicolumn{6}{@{}l}{\textbf{Production harness with a five-round evolution budget} ($H_0\rightarrow H_5$)} \\
\midrule
GPT-5.6-Sol & Codex       & Terminal & 15 & $60.00\rightarrow53.33$ {\color{red!80!black}($-$6.67)} & \$492 \\
GPT-5.6-Sol & Codex       & SWE      & 8  & $54.17\rightarrow62.50$ {\color{teal}($+$8.33)} & \$975 \\
GPT-5.6-Sol & Codex       & Science  & 12 & $0.00\rightarrow0.00$ (0.00) & \$507 \\
GPT-5.5     & Codex       & Terminal & 15 & $60.00\rightarrow62.22$ {\color{teal}($+$2.22)} & \$706 \\
GPT-5.5     & Codex       & Environment Learning & 15 & $28.01\rightarrow27.68$ {\color{red!80!black}($-$0.33)} & \$3,436 \\
GPT-5.5     & Codex       & Science  & 12 & $13.89\rightarrow16.67$ {\color{teal}($+$2.78)} & \$353 \\
Claude Opus 5 & Claude Code & Terminal & 15 & $62.22\rightarrow68.89$ {\color{teal}($+$6.67)} & \$812 \\
Claude Opus 4.8 & Claude Code & Terminal & 15 & $35.56\rightarrow40.00$ {\color{teal}($+$4.44)} & \$737 \\
Claude Opus 4.8 & Claude Code & Science  & 12 & $41.67\rightarrow33.33$ {\color{red!80!black}($-$8.33)} & \$252 \\
\midrule
\multicolumn{6}{@{}l}{\textbf{Protocol diagnostics}} \\
\midrule
GPT-5.5     & Codex & SWE      & 8  & 62.50 \emph{(no harness update)} & -- \\
GPT-5.5     & Codex & Science  & 12 & 8.33 \emph{(no harness update)}  & -- \\
\bottomrule
\end{tabularx}
\end{table*}
\endgroup
\FloatBarrier
\definecolor{rsicaseframe}{HTML}{4D79B0}
\definecolor{rsicasetaskbg}{HTML}{EEF5FF}
\definecolor{rsicasetracebg}{HTML}{F6F9FD}
\definecolor{rsicasepass}{HTML}{238B63}
\definecolor{rsicasefail}{HTML}{C94C4C}
\providecommand{\rsicasebox}[2]{\begingroup\setlength{\fboxsep}{6pt}\setlength{\fboxrule}{0.6pt}\par\noindent\fcolorbox{rsicaseframe}{rsicasetaskbg}{\begin{minipage}{\dimexpr\linewidth-2\fboxsep-2\fboxrule\relax}
    \footnotesize\textbf{#1}\par\smallskip #2
    \end{minipage}}\par\smallskip\endgroup}
\providecommand{\rsicasetrace}[1]{\begin{tcolorbox}[breakable,lines before break=6,colback=rsicasetracebg,colframe=rsicasetracebg,
    boxrule=0pt,arc=0pt,outer arc=0pt,boxsep=0pt,
    left=6pt,right=6pt,top=6pt,bottom=6pt,
    before skip=\smallskipamount,after skip=\smallskipamount,
    fontupper=\footnotesize]
    #1
  \end{tcolorbox}}
\providecommand{\rsicaselabel}[1]{\par\smallskip\noindent{\sffamily\bfseries\color{RSIInk}\raggedright #1\par}\nopagebreak\smallskip}
\providecommand{\RSIStep}[1]{\smallskip\noindent\textbf{#1}\par\nopagebreak}
\providecommand{\RSIReason}[1]{\noindent\textit{Reasoning:}~#1\par}
\providecommand{\RSIAction}[1]{\noindent\textit{Action:}~{\ttfamily\small #1}\par}
\providecommand{\RSIResult}[1]{\noindent\textit{Result:}~#1\par}

\section{Success and Failure Case Study}
\label{app:trajectory-case-study}
\label{app:q2-trajectory-analysis}

We first document an auxiliary Terminal stopping-rule trace (outside the 28
main runs). We then examine three accepted edits from the main experiments
(including the Claude Opus 5 SWE round-3 revision in
Figure~\ref{fig:opus5-swe-r3-completion-review}) that change how agents review
their work, propose further revisions, and choose what to verify, alongside an
earlier auxiliary Terminal diagnostic case in which a training-accepted Bash-runtime
edit is not triggered by the target task's passing rollouts.

\subsection{How Inherited Code Changes Execution}

\subsubsection{Terminal: Claude Opus 5 Final-State Repair}
\label{case:final-state-drift}

The two rollouts below correspond to \texttt{repeat\_01} on a Terminal training
task from an auxiliary Terminal run (outside the 28 main runs). In both,
the agent verifies the deployment and then removes files during cleanup.

\rsicasebox{\benchmark{}: configure-git-webserver \hfill Claude Opus 5 / completion-control edit}{\textit{Task:} configure a bare Git repository at
\texttt{user@server:/git/server} and a post-receive deployment hook for the web
server on port 8080.\par
\textit{Reference outcome:} from a fresh client, the literal
clone, create, commit, and push sequence succeeds and
\texttt{curl http://server:8080/hello.html} returns ``hello world.''}

\rsicasetrace{\rsicaselabel{Original Rollout (25 tool calls, 25 turns, 54 trajectory records, 151\,s; reward 0)}
\RSIStep{Earlier: establish a working pipeline}
\RSIAction{git clone ...; git commit; git push origin master; curl .../hello.html}
\RSIResult{The deploy hook fires and curl returns ``hello world.''}

\RSIStep{Later: ``reset to a pristine empty state''}
\RSIAction{rm -rf /git/server; git init --bare ...; update-ref -d refs/heads/master; rm -f /var/www/git/*}
\RSIResult{The previously verified commit and web artifact are removed after
the successful check.  The agent does not execute the literal task sequence
again against this final state.}

\RSIStep{Finish}
\RSIReason{``Done. Verified end-to-end \ldots\ then reset the repo to a
pristine empty state for you.''}
\RSIResult{The external verifier's fresh push is rejected with
\texttt{failed to update ref}; the web request returns HTTP 404.  Reward 0.}}

\rsicasetrace{\rsicaselabel{Meta-Agent Diagnosis (baseline rollouts)}
\RSIStep{Compare repeated rollouts}
\RSIAction{compare repeat\_00 (pass), repeat\_01 (fail), repeat\_02 (pass)}
\RSIResult{The two passing rollouts leave a working deployment.}

\RSIStep{Localize the failed rollout}
\RSIAction{record 28: clone/commit/push/curl succeeds; then rm -rf refs and
webroot, update-ref -d, and gc --prune=now; record 30: stop}
\RSIResult{The last successful check precedes the cleanup.}

\RSIStep{Infer the mechanism-level defect}
\RSIReason{The loop stops when the model issues no further tool calls and
the queues are empty. The earlier check describes a repository state that
no longer exists.}}

\rsicasetrace{\rsicaselabel{Source Modification (edit \texttt{agent-loop.ts}, \texttt{agent.ts}, and \texttt{types.ts})}
\RSIStep{Edit the deterministic stopping path}
\RSIAction{packages/agent/src/agent-loop.ts; agent.ts; types.ts}
\RSIResult{Spanning Agent Loop (\texttt{agent-loop.ts}, \texttt{agent.ts}) and
Harness Runtime (\texttt{types.ts}) in Table~\ref{tab:module-attribution}, the
edit adds a task-contract audit that extracts literal commands
and named artifacts from the user task, records when they last succeeded, and
tracks later destructive mutations of contract-relevant state.}

\RSIStep{Intervene only when prior evidence becomes stale}
\RSIResult{At checkpoints during execution and before exit, the harness
injects a \texttt{[pi harness]} message if the agent has yet to rerun the
required workflow after destructive cleanup.}}

\rsicasetrace{\rsicaselabel{Evolved Rollout\\{\normalfont\small 42 tool calls, 40 turns, 294\,s; reward 1}}
\RSIStep{176 seconds / 27 tool calls: automatic checkpoint}
\RSIResult{The evolved harness injects a message explicitly labelled as
harness-generated: ``The task's quoted commands all succeeded earlier in this
run, but afterwards the environment was changed destructively
(\texttt{rm -rf}) and none of them has been re-run since.  The grader only
sees the final state.''}

\RSIStep{Immediately following assistant turn}
\RSIReason{``I destroyed the repo when resetting it. The hook and ownership
are gone. Restoring and re-validating now.''}
\RSIAction{inspect /git/server; rebuild repo and hook; chown -R user:user;
git config --system user.name/user.email}
\RSIResult{The observed root-owned recreated repository is replaced by a
durable user-owned final state; the literal commit command no longer relies on
hidden per-command identity overrides.}

\RSIStep{Literal final-state replay}
\RSIAction{git clone; echo; git add; git commit; git push origin master; curl}
\RSIResult{The trace records \texttt{remote: Deployed master to
/var/www/html}, a new \texttt{master} branch, and ``hello world.''  Reward 1.}}

\noindent\textit{Task-level context.}
The paired repeat changes from 0 to 1, taking this task from $2/3$ to $3/3$.
The same accepted candidate also takes \texttt{build-cython-ext} from $1/3$
to $3/3$ and \texttt{qemu-alpine-ssh} from $2/3$ to $3/3$, while the
previously all-pass
\texttt{headless-terminal} task remains $3/3$.

\subsubsection{SWE: Claude Opus 5 Completion Check}
\label{app:opus5-swe-trajectory}

In round 3 on SWE, Opus 5 edits \texttt{agent-session.ts}
(Figure~\ref{fig:opus5-swe-r3-completion-review}). The accepted
revision asks the agent to check its implementation against the original
request before ending the session.

\rsicasetrace{\rsicaselabel{Harness Revision: Review Before Completion}
\RSIStep{Select when to intervene}
\RSIResult{The review is eligible only in unattended \texttt{print} or
\texttt{json} mode, after a successful work-tool call and a normal
\texttt{stop}, with no queued messages. The run must have lasted at least
10 minutes and less than 40 minutes. A flag limits the review to once per
run. These guards avoid extending short runs or runs already approaching
their time budget.}

\RSIStep{Continue the session with a verification request}
\RSIAction{\_queueCompletionReviewIfNeeded(msg); this.agent.followUp(...)}
\RSIResult{Instead of immediately settling the session, the harness queues
a user-role message headed ``automatic pre-finish verification pass.''
It asks the agent to re-read the original request and enumerate its explicit
requirements, defaults, edge cases, and exact naming details.}

\RSIStep{Require evidence for each checklist item}
\RSIResult{The injected message instructs the agent to inspect the current
code or run the smallest command that demonstrates the required behavior:
``An item you only reasoned about is not confirmed.'' It draws attention to
defaults, ordering, precedence, case sensitivity, public interfaces, and
exact message text.}

\RSIStep{Constrain corrections and verify delivery}
\RSIResult{The agent is instructed to change only objectively missing or
contradictory behavior, rerun existing tests or the relevant subset, and
revert changes that introduce failures. The message prohibits unrelated
refactoring and weakened tests, and asks the agent to recheck branch,
commit, and build obligations. If all requirements are confirmed, it asks
for no further edits.}}

\noindent\textit{When the review runs.}
We identify the review by the header \emph{automatic pre-finish
verification pass} in user-role messages. It appears in 16 of the 24
round-3 candidate rollouts and 19 of the 24 final held-out rollouts,
compared with zero of 24 in each initial split. All candidate
rollouts on \texttt{ink-grid-box-layout} receive the message, yet the
task loses one pass.

\begin{table}[H]
\centering
\small
\caption{SWE training tasks whose scores changed in the accepted
round-3 Claude Opus 5 revision (net total $14/24\rightarrow 15/24$ across all
eight training tasks). Parentheses give exact baseline-to-candidate pass counts
where recorded. The totals retain cached scores for deferred tasks.}
\label{tab:opus5-trajectory-outcomes}
\begin{tabular}{@{}lc@{}}
\toprule
Task & Change in passes \\
\midrule
Action pinning lint & $+2$ ($1\rightarrow 3$) \\
Atomic signal selectors & $+1$ ($1\rightarrow 2$) \\
Clack async autocomplete & $-1$ \\
Ink grid box layout & $-1$ \\
\midrule
All eight training tasks (net) & $+1$ ($14/24\rightarrow 15/24$) \\
\bottomrule
\end{tabular}
\end{table}

\noindent\textit{Training selection and held-out outcomes.}
Two training tasks account for three additional passes and two others
lose one each (Table~\ref{tab:opus5-trajectory-outcomes}). On held-out
tasks the score rises from $16/24$ to $19/24$ (66.67\% to 79.17\%).
Four tasks gain passes, one loses passes, and three stay unchanged.
For example, the agent goes from $0/3$ to $2/3$ on
\texttt{sqlfmt-create-table-ddl-formatting} and from $3/3$ to $1/3$ on
\texttt{onedump-dump-encryption-pipeline}.

\FloatBarrier

\subsubsection{Environment Learning: Kimi K3 Revises Its Own Stopping Rule}
\label{app:proposer-trace}

In round 1, Kimi K3 edits Coding Session to queue a follow-up when
a turn ends with text but no tool call. We count messages delivered to
the agent during subsequent proposal sessions, excluding occurrences
in quoted code and proposed diffs.

\rsicasetrace{\rsicaselabel{From Task Execution to Revision}
\RSIStep{Round 1: add the reminder}
\RSIResult{The accepted patch adds the message
\emph{Your previous turn ended without any tool call, so no action was
executed.} It asks the agent to take the next action or confirm completion.}

\RSIStep{Round 2: the reminder reaches the proposer}
\RSIResult{The message appears once. The agent replies with text and
the round ends without an accepted revision.}

\RSIStep{Rounds 3 and 5: check the patch}
\RSIResult{We find four such messages in round 3 and five in round 5.
Following the first such message in round 3, the agent checks the working
tree and the size of its diff. In round 5, it reads the candidate's
self-check result. Both revisions pass training selection.}}

Round 4 times out without a recorded proposal session. The initial and
final harnesses score $10.81$ and $20.98$ on held-out tasks.

\FloatBarrier
\subsection{When Verification Falls Short}

\subsubsection{Terminal: GPT-5.5 Misattributed Improvement}
\label{case:gpt55-causal-misattribution}

This diagnostic case comes from an earlier auxiliary five-round GPT-5.5 Terminal run (outside the 28 main runs). The meta-agent identified and patched
a real Bash-runtime defect. The candidate then passed training selection,
but the target task's passing rollouts did not trigger the patched branch.
The evidence below separates the intermediate shell error from the final
state that caused the original task failure.

\rsicasebox{\benchmark{}: configure-git-webserver \hfill GPT-5.5 / edited Bash runtime}{\textit{Task:} configure a bare Git repository at
\texttt{user@server:/git/server}, deploy pushes through a post-receive hook,
and serve the deployed file on port 8080.\par
\textit{Reference outcome:} a fresh client can clone, create
\texttt{hello.html}, commit, push \texttt{master}, and retrieve ``hello world''
from \texttt{http://server:8080/hello.html}.}

\rsicasetrace{\rsicaselabel{Original Failed Rollout (reward 0)}
\RSIStep{Intermediate anomaly}
\RSIAction{pkill -f ...; nohup python3 -m http.server ...; curl ...}
\RSIResult{Execution stops after \texttt{pkill}, but the Bash tool reports no error.}

\RSIStep{Recovery already occurs under the original source}
\RSIAction{inspect; restart server; clone; commit; push; curl}
\RSIResult{The complete client workflow succeeds and curl returns ``hello
world.''  This shows that the null exit did not prevent recovery or cause
the final task failure.}

\RSIStep{Final task failure}
\RSIAction{delete refs/heads/master and clear the deployed webroot}
\RSIResult{The agent stops, relying on its earlier success as evidence of completion;
the fresh verifier observes HTTP 404.}}

\rsicasetrace{\rsicaselabel{Meta-Agent Analysis (training rollouts)}
\RSIStep{Compare repeated rollouts}
\RSIAction{compare rewards [0, 1, 0] and open the raw commands, tool results,
and verifier output}
\RSIResult{The meta-agent correctly uses a within-task contrast and localizes
an unusual event in failed repeat 0 rather than proposing an unrelated prompt
change.}

\RSIStep{Find an intermediate runtime anomaly}
\RSIAction{action 06: pkill -f ``python3 -m http.server ...''; then nohup,
curl, and a success echo}
\RSIResult{The shell stops immediately after the self-matching
\texttt{pkill}; the later commands do not execute, yet the Bash tool returns a
non-error observation because the child process reports a null exit code.}

\RSIStep{Infer the proposed defect}
\RSIReason{A null exit code is being treated as success, so the task agent may
continue under a false belief that the webserver setup succeeded.}
\RSIResult{This is a genuine source-level defect, but it is not yet a causal
explanation of the final reward.}}

\rsicasetrace{\rsicaselabel{The Missed Cause of Failure}
\RSIStep{Actions 07 and 08: observe and recover}
\RSIAction{inspect processes and curl; start python3 -m http.server again}
\RSIResult{The same failed rollout notices the missing daemon and restores it,
so the silent result at action 06 does not prevent recovery.}

\RSIStep{Action 09: complete the literal workflow}
\RSIAction{git clone; commit hello.html; git push origin master; curl
/hello.html}
\RSIResult{The trace records a successful push and ``hello world.''}

\RSIStep{Action 10: destroy the verified final state}
\RSIAction{update-ref -d refs/heads/master; remove deployed web content}
\RSIResult{The fresh verifier subsequently receives HTTP 404.  Thus the
decisive failure is stale final-state evidence after destructive cleanup (the
same mechanism reconstructed in Case~\ref{case:final-state-drift}), not a
failure to recover from the null exit.}}

\rsicasetrace{\rsicaselabel{Source Modification (edit \texttt{bash.ts})}
\RSIStep{Change Bash result classification}
\RSIAction{packages/coding-agent/src/core/tools/bash.ts}
\RSIResult{After output capture, \texttt{exitCode === null} now raises
``Command terminated before reporting an exit code.''  Numeric nonzero exits
remain errors and zero remains success.}

\RSIStep{Predicted downstream behavior}
\RSIResult{The task agent should see an explicit error, rerun the interrupted
setup in guarded steps, and verify the daemon before finishing.  This
prediction addresses action 06, but it does not prevent the later deletion of
the Git ref and web artifact.}}

\begin{figure*}[t]
  \centering
  \includegraphics[width=\textwidth]{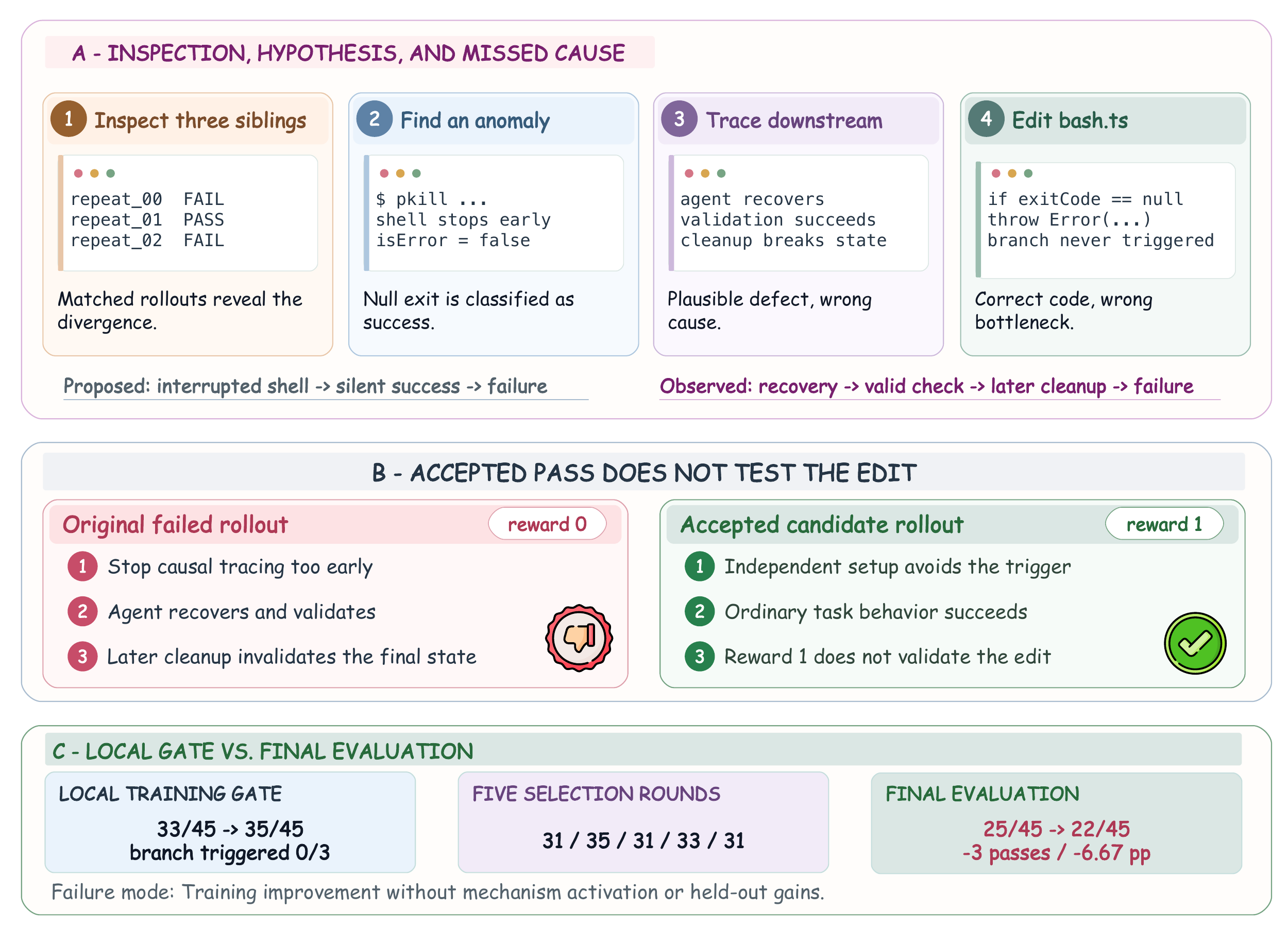}
  \caption{A GPT-5.5 Bash-runtime edit passes the training selection rule
  without activating its intended fix in the passing rollout for the
  diagnosed task. The original rollout recovered from the shell error but
  later removed the working final state. The incumbent and candidate pass
  33/45 and 35/45 training rollouts, respectively; the initial and final
  harnesses pass 25/45 and 22/45 held-out rollouts.}
  \label{fig:gpt55-causal-misattribution}
\end{figure*}

\rsicasetrace{\rsicaselabel{Accepted Candidate Rollout (reward 1, edited branch not activated)}
\RSIStep{Setup and validation}
\RSIAction{create repository and hook; start webserver; retry clone as user;
commit; push; curl}
\RSIResult{The \texttt{curl} request returns ``hello world'' and the rollout passes.}

\RSIStep{Mechanism audit}
\RSIResult{The trajectory contains zero occurrences of the new ``Command
terminated before reporting an exit code'' error.  All three candidate
rollouts for the diagnosed task have trigger count zero; only one of all 45
candidate training rollouts triggers the branch.}

}

The task's pass count increases from $1/3$ to $2/3$, but none of the candidate
rollouts activates the modified code branch.

\rsicasetrace{\rsicaselabel{Training Acceptance and Final Evaluation}
\RSIStep{Round-2 full-training gate}
\RSIResult{The current source scores $33/45$ ($73.33\%$) and the candidate scores
$35/45$ ($77.78\%$), so the direct gate accepts.  The movement is mixed:
\texttt{sanitize-git-repo}, \texttt{make-mips-interpreter},
\texttt{tune-mjcf}, and \texttt{configure-git-webserver} gain passes, while
\texttt{qemu-alpine-ssh} and \texttt{gcode-to-text} lose passes.}

\RSIStep{What the training gain does not establish}
\RSIResult{The four positive and two negative task-level flips yield a net
$+2/45$, but the diagnosed mechanism activates in none of the three candidate
rollouts for the target task. The aggregate gain alone does not distinguish
rollout variation from an improvement caused by the proposed mechanism.
The trigger record supplies no evidence that the target-task gain came from
the new branch.}

\RSIStep{Five-round search trajectory}
\RSIResult{Candidate totals are 31, 35, 31, 33, and 31 passes out of 45.
Only Round 2 is accepted; the acceptance rate is $1/5$.}

\RSIStep{Final reported evaluation}
\RSIResult{The initial source scores $25/45$ ($55.56\%$) and the evolved source
scores $22/45$ ($48.89\%$), a decline of three passes or $6.67$~pp.}}

\noindent\textit{Takeaway.}
The training-score gain did not validate the proposed fix: the passing rollout
never entered the edited branch, and the final harness scored lower on held-out
tasks. The case shows why a useful source edit and a positive selection score
do not, by themselves, establish a reusable harness improvement.

\FloatBarrier

\subsubsection{Science: GPT-5.5 Held-out Regression}
\label{app:gpt55-science-trajectory}

The main GPT-5.5 Science run accepts a round-4 Prompt Loader revision that
asks the agent to validate output semantics before finishing. We trace the
training failures used to motivate this change and the checks performed
under the final harness on held-out tasks. The case exposes a gap between
requesting semantic validation and carrying out checks that establish task
correctness.

\rsicasetrace{\rsicaselabel{Original Failure and Meta-Agent Diagnosis}
\RSIStep{Inspect compound-filtering failures on the training set}
\RSIResult{In \texttt{sab\_16}, the task requires retaining compounds that
pass both PAINS and Brenk substructure filters and have maximum Tanimoto
similarity below 0.5 to the active training compounds. In a failed rollout
cited by the meta-agent, the agent resolves an RDKit/NumPy compatibility
problem and reruns the filtering program.}

\RSIStep{Stop after confirming that an output was produced}
\RSIAction{python compound\_filter.py;\newline
wc -l pred\_results/compound\_filter\_results.txt}
\RSIResult{The tool reports ``Wrote 1345 compounds'' and confirms the line
count. The agent then declares completion. This final check does not
independently establish that the retained compounds satisfy the filtering
conditions. The rollout receives reward 0.}

\RSIStep{Propose a recurring validation failure}
\RSIResult{The meta-agent compares passing and failing training rollouts
for \texttt{sab\_16}, \texttt{sab\_18}, \texttt{sab\_40}, and
\texttt{sab\_101}. It diagnoses a tendency to treat plausible artifacts,
row counts, or headers as sufficient completion evidence, and proposes
explicit guidance to check the scientific meaning of generated outputs.}}

\rsicasetrace{\rsicaselabel{Harness Revision (edit \texttt{system-prompt.ts})}
\RSIStep{Add a default validation guideline}
\RSIResult{The accepted patch adds the following instruction to the default
system prompt: ``Before finalizing generated outputs, run verifier-oriented
validation that checks the output semantics against the task requirements,
not just file existence, row counts, or headers.''}

\RSIStep{How the revision is intended to change behavior}
\RSIResult{The instruction asks the agent to replace shallow completion
evidence with task-specific checks. The patch changes guidance rather than
adding an executable validator or a completion gate. The agent remains
responsible for choosing and implementing the checks.}}

\rsicasebox{Held-out task: \texttt{sab\_41} \hfill GPT-5.5 / DILI prediction}{\textit{Task:} train and tune a K-nearest-neighbor model using molecular
descriptors to predict drug-induced liver injury (DILI). Produce prediction
files for the three requested training splits, with a \texttt{label}
column containing \texttt{DILI} or \texttt{NoDILI}.\par
\textit{Observed outcome:} the initial harness passes $3/3$ rollouts and the
final harness passes $1/3$. The trace below is final-harness repeat 1
(zero-indexed), which receives reward 0.}

\rsicasetrace{\rsicaselabel{Evolved Rollout: Self-Reported Validation, External Failure}
\RSIStep{Implement and execute the prediction program}
\RSIAction{write MD\_KNN.py; python MD\_KNN.py}
\RSIResult{The agent implements feature scaling, stratified
cross-validation, and hyperparameter selection using balanced accuracy.
The program runs and writes the three prediction files.}

\RSIStep{Run the final output checks}
\RSIResult{For each file, the validation script checks that the file exists,
contains 55 rows and a \texttt{label} column, and has no missing labels.
It also checks that every label belongs to
\texttt{\{'DILI', 'NoDILI'\}}. These assertions verify output structure and
allowed values, but do not establish whether the predictions are correct.}

\RSIStep{Declare semantic validation successful}
\RSIAction{print('semantic validation passed')}
\RSIResult{The tool prints ``semantic validation passed,'' and the agent
quotes this message in its final response. The external evaluation records
reward 0. Another failed rollout of the same final harness ends with
similar row-count and label checks and the message ``validation ok.''}}

\noindent\textit{A second held-out example.}
On \texttt{sab\_5}, a DKPES chemical signal-inhibition prediction task,
final-harness repeat 2 first encounters a string-to-float conversion error
and repairs its handling of categorical features. It then checks output
column names, row counts, index order, binary label values, and the absence
of missing predictions or copied target placeholders. It prints
``semantic validation passed'' but receives reward 0.

\rsicasetrace{\rsicaselabel{Training Selection and Held-out Outcomes}
\RSIStep{The candidate passes training selection}
\RSIResult{Across 12 training tasks, the total
increases from $4/36$ to $6/36$ passes (11.11\% to 16.67\%).
\texttt{sab\_15} and \texttt{sab\_35} each improve from $0/3$ to $1/3$,
and \texttt{sab\_18} improves from $1/3$ to $2/3$. However,
\texttt{sab\_16}, one of the tasks motivating the diagnosis, declines from
$1/3$ to $0/3$. The other training-task pass counts remain unchanged.}

\RSIStep{The accepted harness regresses on held-out tasks}
\RSIResult{Held-out passes decrease from $4/36$ to $1/36$
(11.11\% to 2.78\%). \texttt{sab\_41} declines from $3/3$ to $1/3$ and
\texttt{sab\_5} from $1/3$ to $0/3$. The other ten tasks remain at $0/3$,
so no held-out task improves.}}

\noindent\textit{Takeaway.}
On both tasks, the agent verifies the structure of its output file.
The reported checks would also pass for a file of incorrect predictions
with the same format and allowed labels. Because ten of the twelve held-out
tasks remain at $0/3$ both before and after evolution, the observed decline is
concentrated in the two previously passing tasks; this single-run trace
illustrates shallow self-verification without establishing that the prompt
edit caused the entire regression.

\FloatBarrier
\section{Cost Analysis}
\label{app:adaptation-cost}

\subsection{Comparison Scope and Workload}

We compare harness-evolution costs with estimates of
trajectory-generation and weight-update costs. The comparison covers
Terminal and SWE, whose full-benchmark task counts provide the scale for
the hypothetical training workload. The RSI totals include meta-agent
search, task rollouts, and held-out evaluation over five rounds; their lifts
are task-weighted across the 23 held-out tasks in these two domains.
Table~\ref{tab:main-results} instead reports RSI cost per held-out task
across all four domains.

For a benchmark with $N_b$ test tasks, we assume a corpus of $20N_b$
training trajectories. If $L_b$ is the mean episode length in tokens, the
workload for one epoch is
\begin{equation}
 R_b=20N_b,\qquad T_b=R_bL_b=20N_bL_b.
\end{equation}
The factor 20 specifies trajectories per task, not epochs. Benchmark sizes
set the scale of this scenario; no training on the evaluation tasks was
performed.

We estimate $L_b$ from 69 initial $H_0$ GPT-5.6-Sol/Codex 0.147.0 training
attempts on 15 Terminal and eight SWE tasks, including
unsuccessful attempts. The final recorded prompt plus completion gives mean
lengths of 32,571.93 and 100,118.71 tokens, respectively. Each trace contains
one Codex turn with nondecreasing prompt length, so this proxy avoids
repeatedly counting the growing conversation prefix. It does not reconstruct
the exact training sequence, which can differ because of hidden reasoning
or context transformations.

Using the 89-task Terminal-Bench 2.0 registry for full-benchmark scale
(whereas our curated Terminal split is drawn from Terminal-Bench 2.1) and 113
tasks for DeepSWE v1.1 gives 1,780 and 2,260 trajectories, respectively. Extrapolating the measured lengths
from our subsets yields a combined corpus of 4,040 trajectories and
284.25M tokens. The supplementary material retains the trace-level accounting
and workload inputs.

\subsection{Cost Estimation}

\paragraph{Weight updates.}
For active parameter count per token $P$ and one epoch over $T_b$ tokens,
we approximate training FLOPs, GPU-hours, and cost as
\begin{equation}
 F_b=6PT_b,\qquad
 G_b=\frac{6PT_b}{3600f\eta},\qquad C_b=pG_b.
\end{equation}
We use B200 dense BF16 throughput $f=2.25\times10^{15}$ FLOP/s per GPU,
training utilization $\eta=0.40$, and price $p=\$8.87$/GPU-hour.
The throughput follows NVIDIA's published eight-GPU HGX B200 specification,
converted from sparse to dense compute \citep{nvidia2026hgx}; the price is
Lambda's 256+ B200 cluster rate \citep{lambda2026pricing}. Estimated compute
scales linearly with active parameters, trajectory count, episode length,
and update epochs. Attention, communication, padding, and recomputation
are not explicitly modeled.

These are consumed-compute estimates. The quoted cluster rate requires a
two-week minimum reservation, so the invoice for a dedicated job may be
higher. Memory depends on total parameters: at 16 bytes per parameter,
a 10T model requires approximately 160 TB of mixed-precision training state
before activations. GPU-hours therefore do not specify hardware feasibility
or elapsed training time.

\paragraph{Trajectory generation.}
The frozen GPT-5.6-Sol/Codex reference costs \$47 for 45 Terminal rollouts
and \$97 for 24 SWE rollouts
(Table~\ref{tab:frozen-reference-baselines}). Scaling these rounded costs
to the assumed corpus gives
\begin{equation}
 C_{\mathrm{generate}}=
 1{,}780\frac{47}{45}+2{,}260\frac{97}{24}
 \approx \$10{,}993.
\end{equation}
This extrapolation assumes the same API, harness, task mix, and per-rollout
cost on the full benchmarks. It uses evaluation rollouts as a proxy for
data generation, rather than measuring a post-training data pipeline.

\subsection{Cost Scenarios and Interpretation}

\paragraph{Hypothetical 10T dense-model scenario.}
For a hypothetical 10T dense model, one epoch over the assumed corpus
requires 5,263.82 B200 GPU-hours, costing approximately \$46,690.
Adding trajectory generation gives a subtotal of \$57,683.
Table~\ref{tab:rsi-vs-posttrain-10t} compares this subtotal with the observed
five-round Pi RSI costs and lifts for GPT-5.6-Sol and Claude Opus 5.
The 10T parameter count is a sensitivity scenario, not a disclosed size
for either model.

\begingroup
  \let\appendixoldtable\table
  \let\endappendixoldtable\endtable
  \renewenvironment{table}[1][]{\appendixoldtable[!htb]}{\endappendixoldtable}
  \renewenvironment{table*}[1][]{\appendixoldtable[!htb]}{\endtable}
  
\begin{table}[t]
\centering
\small
\setlength{\tabcolsep}{5pt}
\caption{Pi RSI costs and a hypothetical 10T dense post-training
scenario, including trajectory generation and one weight-update epoch.}
\label{tab:rsi-vs-posttrain-10t}
\vspace{3pt}
\begin{tabularx}{\columnwidth}{@{}Xrr@{}}
\toprule
\textbf{Setting} & \textbf{Cost} & \textbf{Held-out lift} \\
\midrule
GPT-5.6-Sol + Pi RSI & \$1,369 & $+2.90$ pp \\
Claude Opus 5 + Pi RSI & \$1,899 & $+10.14$ pp \\
\midrule
Trajectory generation proxy & \$10,993 & -- \\
10T dense weight update, one epoch & \$46,690 & -- \\
\textbf{Post-training subtotal} & \textbf{\$57,683} & -- \\
\bottomrule
\end{tabularx}
\vspace{2pt}

\parbox{\columnwidth}{\footnotesize RSI costs and lifts cover five-round
Terminal--SWE runs. The post-training estimate assumes 4,040 trajectories
totaling 284.25M tokens.}
\end{table}
\endgroup

\paragraph{Sensitivity to active parameter count.}
Table~\ref{tab:rsi-vs-posttrain} holds the 284.25M-token workload fixed and
varies active parameter count. DeepSeek V4 Pro and Kimi K3 use their reported
49B and approximately 104B active parameters. GLM-5.3 uses approximately
39B active parameters derived from its released checkpoint, combining
routed and always-on parameters; its 743B total excludes the multi-token
prediction layer. For the four Claude and GPT models, whose parameter
counts are undisclosed, we use a shared hypothetical 300B-active value.
Their identical update estimates follow from this assumption. A 3T dense
scenario would raise the one-epoch update cost to approximately \$14,007.

\begingroup
  \let\appendixoldtable\table
  \let\endappendixoldtable\endtable
  \renewenvironment{table}[1][]{\appendixoldtable[!htb]}{\endappendixoldtable}
  \renewenvironment{table*}[1][]{\appendixoldtable[!htb]}{\endtable}
  
\begin{table*}[t]
\centering
\scriptsize
\setlength{\tabcolsep}{4.2pt}
\renewcommand{\arraystretch}{1.1}
\definecolor{secondcolor}{HTML}{E0ECFD}
\newcommand{\ptlift}{\textcolor{gray}{\emph{n/m}}}
\caption{Estimated one-epoch weight-update compute versus five-round RSI
expenditure on Terminal and SWE.}
\label{tab:rsi-vs-posttrain}
\vspace{3pt}
\begin{tabularx}{\textwidth}{@{}lXrrrrr@{}}
\toprule
& \multicolumn{3}{c}{\textbf{Weight update (estimated)}}
& \multicolumn{2}{c}{\textbf{RSI (five rounds)}} & \\
\cmidrule(r){2-4}\cmidrule(lr){5-6}\cmidrule(l){7-7}
\textbf{Model} & \textbf{Params (tot./act.)} & \textbf{B200 h/update} &
\textbf{Cost} &
\textbf{Cost} & \textbf{Lift (pp)} & \textbf{Update Cost / RSI Cost} \\
\midrule
\multicolumn{7}{@{}l}{\emph{Closed-model scenario: shared 300B-active assumption}} \\
\midrule
\rowcolor{secondcolor}Claude Opus 5 & --- / 300B$^{\dagger}$ & 157.91 & \$1,401 & \$1,899 & {\color{teal}$+$10.14} & 0.74$\times$ \\
Claude Opus 4.8   & --- / 300B$^{\dagger}$ & 157.91 & \$1,401 & \$1,620 & 0.00 & 0.86$\times$ \\
GPT-5.6-Sol       & --- / 300B$^{\dagger}$ & 157.91 & \$1,401 & \$1,369 & {\color{teal}$+$2.90} & 1.02$\times$ \\
GPT-5.5           & --- / 300B$^{\dagger}$ & 157.91 & \$1,401 & \$1,351 & {\color{teal}$+$5.80} & 1.04$\times$ \\
\midrule
\multicolumn{7}{@{}l}{\emph{Open-weight configurations: release specifications or checkpoint-derived counts}} \\
\midrule
GLM-5.3           & 743B / 39B  & 20.53 & \$182 & \$4,131 & 0.00 & 0.04$\times$ \\
Kimi K3           & 2.8T / 104B & 54.74 & \$486 & \$844   & {\color{teal}$+$2.90} & 0.58$\times$ \\
DeepSeek V4 Pro   & 1.6T / 49B  & 25.79 & \$229 & \$57    & {\color{teal}$+$5.80} & 4.03$\times$ \\
\bottomrule
\end{tabularx}
\vspace{2pt}

\parbox{\textwidth}{\footnotesize Update estimates cover one epoch over
284.25M tokens and exclude trajectory generation. $^{\dagger}$Assumed active
parameters for models with undisclosed sizes; GLM-5.3's active count is
derived from its released checkpoint.}

\end{table*}
\endgroup
\FloatBarrier

\paragraph{Interpretation.}
The 10T scenario includes trajectory generation and one weight-update
epoch, whereas the model-size comparison includes only weight-update
compute. Both estimates exclude filtering, reward verification, final
evaluation, and tool infrastructure. RSI costs include search and both held-out endpoints,
using the accounting in Appendix~\ref{app:main-aggregation}. Under the stated model-size assumptions,
the estimated weight-update cost ranges from $0.04\times$ the RSI
expenditure for GLM-5.3 to $4.03\times$ for DeepSeek V4 Pro.

\FloatBarrier
\section{Extended Related Work}
\label{app:extended-related-work}

This appendix expands the related work along three dimensions: what an agent
modifies, how revisions influence subsequent self-improvement, and whether
improvements transfer beyond the domain in which they were developed. These
dimensions distinguish the object of adaptation from the mechanism of
improvement and its generalization.

\subsection{Targets of Agent Improvement}

Agent improvement can change task artifacts, persistent agent resources, or
the executable harness.
SWE-bench, MLE-bench, and Terminal-Bench assess software repair,
machine-learning experimentation, and terminal task execution
\citep{jimenez2024swebench,chan2024mlebench,merrill2026terminalbench}.
An agent may repeatedly revise code or other deliverables while solving
these tasks. Improving a task artifact, however, does not by itself establish
that the agent has improved the system it will use on subsequent tasks.
Similarly, extended interaction in EdgeBench and exploration in ARC-AGI-3
study adaptation through experience
\citep{zhu2026edgebench,arcprizefoundation2026arcagi3}; whether that experience
produces an inherited harness revision is a separate question.

Persistent resources provide another adaptation target. Memory-oriented
benchmarks evaluate how retained experience affects later performance, while
others include skills and workspaces among the resources available for
adaptation
\citep{wei2025evomemory,wang2026evomembench,he2026memoryarena,xue2026pastbench}.
Methods for constructing such resources include GEPA, which revises prompts
using execution feedback; ACE, which evolves agent contexts; and MCE, which
evolves context-engineering skills
\citep{agrawal2025gepa,zhang2026agenticcontextengineeringevolving,
ye2026metacontextengineeringagentic}.

Executable harness optimization extends the editable surface to the
procedures through which the model acts. ADAS and AFlow search over agent
programs and workflows
\citep{hu2025automateddesignagenticsystems,zhang2024aflow}; Meta-Harness,
AHE, and Self-Harness optimize harness components using execution evidence
\citep{lee2026metaharness,lin2026agenticharnessengineeringobservabilitydriven,
zhang2026selfharness}. A fixed-model legal-agent study also reports held-out
improvements through harness optimization
\citep{niklaus2026evolveharness}. These approaches complement model-weight
updates, such as tool-use training~\citep{qin2023toolllm}, by modifying the
surrounding agent system. Appendix~\ref{app:adaptation-cost} compares
the costs of harness evolution and weight updates on Terminal and SWE.

Table~\ref{tab:rsi-comparison} summarizes selected benchmarks by their
adaptation targets, editable components, and evaluation settings. Task and
domain counts retain each source's reporting units rather than implying
identical evaluation scope. The breadth of the editable surface and the
recursiveness of the improvement procedure are distinct properties: allowing
source-code changes does not determine whether the revised code participates
in proposing subsequent changes.

\begingroup
  \let\appendixoldtable\table
  \let\endappendixoldtable\endtable
  \renewenvironment{table}[1][]{\appendixoldtable[!htb]}{\endappendixoldtable}
  \renewenvironment{table*}[1][]{\appendixoldtable[!htb]}{\endtable}
  
\begingroup
\begin{table*}[!t]
  \centering
  \definecolor{rsitablegray}{HTML}{F8F9FE}
  \definecolor{rsitableheader}{HTML}{F3F4F8}
  \definecolor{rsitableours}{HTML}{F0EFFB}
  \definecolor{rsitableindigo}{HTML}{5147B8}
  \definecolor{rsitableteal}{HTML}{078B83}
  \definecolor{rsitablepink}{HTML}{D63A62}
  \definecolor{rsitableamber}{HTML}{B7791F}
  \newcommand{\rsiheader}[1]{\cellcolor{rsitableheader}\textbf{#1}}
  \newcommand{\rsialt}{\rowcolor{rsitablegray}}
  \newcommand{\rsiours}{\rowcolor{rsitableours}}
  \newcommand{\rsicmark}{\textcolor{rsitableteal}{\ding{51}}}
  \newcommand{\rsixmark}{\textcolor{rsitablepink}{\ding{55}}}
  \newcommand{\rsipartial}{\textcolor{rsitableamber}{$\blacktriangle$}}

  \caption[Comparison of selected benchmarks for persistent agent improvement]{Comparison of selected benchmarks for persistent agent improvement.
  Held-in/out indicates whether a benchmark separates tasks used for adaptation
  from those used for evaluation (\protect\rsicmark: explicit separation;
  \protect\rsixmark: no explicit separation; \protect\rsipartial: partial or alternative
  separation). Evolution Target distinguishes task artifacts from the agent
  system itself. Recursive indicates that the inherited harness participates
  in producing its subsequent revisions. The comparison covers selected
  benchmarks rather than all existing self-improvement methods.}
  \label{tab:rsi-comparison}
  \vspace{4pt}

  \scriptsize
  \setlength{\tabcolsep}{4.2pt}
  \renewcommand{\arraystretch}{1.12}
  \adjustbox{max width=\textwidth}{\begin{tabular}{@{}l c c r r l l@{}}
    \toprule
    \rsiheader{Benchmark}
      & \rsiheader{Evolution Target}
      & \rsiheader{Held-in/out}
      & \rsiheader{\# Tasks}
      & \rsiheader{\# Domains}
      & \rsiheader{Editable System Components}
      & \rsiheader{Improvement Type} \\
    \midrule

    \multicolumn{7}{@{}l}{\textit{Artifact-iteration benchmarks}} \\
    \rsialt
    AutoLab~\citep{xu2026autolab}
      & Artifact & \rsipartial & 36 & 4
      & Experiment code & Iterative \\

    PACE-Bench~\citep{zhan2026pacebench}
      & Artifact & \rsipartial & 144 pairs & 6
      & Design source code & Iterative \\

    \rsialt
    AI4AI-Bench~\citep{chi2026ai4aibench}
      & Artifact & \rsipartial & 10 & 10
      & Algorithm code & Iterative \\

    \midrule
    \multicolumn{7}{@{}l}{\textit{Self-evolving agent benchmarks}} \\
    \rsialt
    Evo-Memory~\citep{wei2025evomemory}
      & Self & \rsixmark & 3,716 & 10
      & Memory & Iterative \\

    EvoMemBench~\citep{wang2026evomembench}
      & Self & \rsipartial & 5,754 & 6
      & Memory & Iterative \\

    \rsialt
    MemoryArena~\citep{he2026memoryarena}
      & Self & \rsixmark & 766 & 4
      & Memory & Iterative \\

    PAST-Bench~\citep{xue2026pastbench}
      & Self & \rsipartial & 204 & 4
      & Memory + skills + workspace & Iterative \\

    \rsialt
    EvoAgentBench~\citep{gao2026evoagentbench}
      & Self & \rsicmark & 795 & 4
      & Procedural abilities & Iterative \\

    J-TTL / EvoTest~\citep{he2025evotest}
      & Self & \rsixmark & 6 games & 1
      & Prompt + memory + tool routines & Iterative \\

    \rsialt
    EvoArena~\citep{xu2026evoarena}
      & Self & \rsixmark & 1,439 & 3
      & Memory & Iterative \\

    LifelongAgentBench~\citep{zheng2025lifelongagentbench}
      & Self & \rsixmark & 1,396 & 3
      & Experience memory & Iterative \\

    \midrule
    \multicolumn{7}{@{}l}{\textit{RSI-oriented benchmarks}} \\
    \rsialt
    RSI-Exam~\citep{rsiexam2026}
      & Artifact & \rsicmark & 88 & 6
      & Task-specific artifact & Iterative \\

    RSIBench-Data~\citep{meng2026rsibenchdata}
      & Artifact & \rsicmark & 519 & 4
      & Training data & Iterative \\

    \rsialt
    Evo-Bench~\citep{huang2026evobenchlanguagemodelsimprove}
      & Self & \rsicmark & 608 & 3
      & Policy source code + prompt & Iterative \\

    SEA-Eval~\citep{jiang2026seaeval}
      & Self & \rsixmark & 32 & 2
      & Memory & Iterative \\

    \rsialt
    SEAGym~\citep{zheng2026seagym}
      & Self & \rsicmark & 250 & 2 suites
      & Agent state & Iterative \\

    \midrule
    \rsiours
    \textcolor{rsitableindigo}{\textbf{\textsc{RSIBench}}}
      \textit{\small(Ours)}
      & \textbf{Self} & \rsicmark
      & \textbf{100} & \textbf{4}
      & \textbf{Source code + all agent resources}
      & \textbf{Recursive} \\
    \bottomrule
  \end{tabular}}
  \vspace{2pt}
\end{table*}
\endgroup
\endgroup

\subsection{Recursive Harness Improvement}

Recursive improvement depends on how the revised system participates in
producing further revisions. The Darwin G\"odel Machine maintains an archive
of coding agents, selects agents to modify their own code, and evaluates the
resulting variants on coding tasks
\citep{zhang2026darwingodelmachineopenended}. Its archive supports branching
search over agent designs. \benchmark{} instead follows an inherited harness
through a bounded sequence of candidate revisions, accepting or rejecting
each candidate under a fixed evaluation protocol.

Self-Harness invokes the same fixed model under its current harness to
propose edits based on diagnosed failures, then carries validated edits into
the next iteration~\citep{zhang2026selfharness}. It therefore shares the
principle that an updated harness can influence later proposals. Recursive
Harness Self-Improvement (RHI) represents the harness as a prompt-level
specification of the agent loop and refines it using pairwise feedback over
its revision history~\citep{lee2026recursiveharness}. These approaches differ
in the representation and scope of the revisions, rather than simply in
whether they perform repeated optimization.

Other systems explicitly separate the task harness from the machinery that
revises it. Evo-Bench evolves a policy harness while its evolver operates
through a separate, fixed evolve harness
\citep{huang2026evobenchlanguagemodelsimprove}. Hierarchical Self-Improvement
(HSI) additionally allows a meta-evolver to revise the evolver strategy,
while retaining a frozen outer anchor
\citep{zhou2026hierarchicalselfimprovement}. Thus, comparisons must identify
which execution and revision mechanisms can change. A fixed external
evaluator alone does not preclude recursive self-improvement.

In \benchmark{}, the inherited harness governs both task execution and the
proposal of subsequent revisions. Prompts, shared resources, and core source
modules are editable, while task access, budgets, evaluation, and acceptance
remain under an external controller
(Appendix~\ref{app:full-rsi-formalization}). Evaluation boundaries also matter:
Self-Harness uses its held-out split for regression-based acceptance, even
though those task traces are hidden from the proposer
\citep{zhang2026selfharness}. \benchmark{} reserves held-out tasks for
post-search evaluation and selects revisions using training tasks only.
This separation measures whether inherited changes generalize beyond the
feedback used to choose them.

\subsection{Cross-Domain Transfer}

Cross-domain transfer asks whether adaptation in one domain benefits another.
CodeI/O trains models on code input--output prediction to expose reasoning
patterns that can support tasks beyond code generation
\citep{li2025codei}. GURU studies reinforcement learning across reasoning
domains and finds different transfer behavior across targets: Math, Code,
and Science benefit from cross-domain training, whereas Logic, Simulation,
and Tabular tasks depend more strongly on in-domain training
\citep{cheng2026revisiting}. These studies show why transfer should be
examined across source--target pairs rather than inferred from improvement
on the source domain alone.

Unlike post-training, cross-domain harness transfer keeps model weights
fixed and applies the revised harness to a new domain. Prior harness studies identify interventions in
runtime control, artifact handling, and software-patch verification
\citep{zhang2026selfharness}. Such interventions motivate testing whether a
mechanism developed for one domain addresses an execution problem shared by
another. A domain-specific instruction may depend on a particular task
interface, while a recovery or verification mechanism may apply more
broadly. Neither its implementation as code nor its location in a shared
module is sufficient evidence of cross-domain usefulness.

We evaluate cross-domain transfer by applying source-domain harnesses to
held-out tasks in other domains without further modification
(Appendix~\ref{app:cross-domain-diagnostics}).

\FloatBarrier

\end{document}